\documentclass{article} 
\usepackage{iclr2027_conference,times}

\usepackage{amsmath,amsfonts,bm}

\def\eqref#1{equation~\ref{#1}}

\def\1{\bm{1}}

\DeclareMathAlphabet{\mathsfit}{\encodingdefault}{\sfdefault}{m}{sl}
\SetMathAlphabet{\mathsfit}{bold}{\encodingdefault}{\sfdefault}{bx}{n}

\usepackage{hyperref}
\usepackage{url}
\usepackage{booktabs}       
\usepackage{amsfonts}       
\usepackage{subfig}         
\usepackage{amsthm}         
\usepackage{nicefrac}       
\usepackage{microtype}      
\usepackage{xcolor}         
\usepackage{makecell}
\usepackage{amsmath} 
\usepackage{hhline}
\usepackage{enumitem}
\usepackage{bbm}
\usepackage{graphicx}
\usepackage{wrapfig}  
\usepackage{array}
\usepackage{mathtools}
\usepackage[linesnumbered,ruled,vlined]{algorithm2e} 
\usepackage{algpseudocode}
\usepackage{tabularx}
\usepackage{subcaption}
\usepackage[page,toc,titletoc]{appendix}
\usepackage{minitoc}
\usepackage{multirow}
\usepackage{tikz}
\usepackage{titletoc}
\usepackage{amssymb} 
\usetikzlibrary{arrows.meta, positioning, quotes}

\mtcsetrules{parttoc}{off}
\PassOptionsToPackage{breakable}{tcolorbox}
\usepackage[most]{tcolorbox}
\usepackage[breakable]{tcolorbox}

\usepackage{longtable}
\usepackage{fvextra}
\usepackage{needspace}

\hypersetup{
    colorlinks,
    linkcolor={red!50!black},
    citecolor={blue!50!black},
    urlcolor={blue!80!black}
}

\tcbset{
  templatebox/.style={
    colback=gray!5,
    colframe=gray!30,
    coltitle=black,
    fonttitle=\fontfamily{ptm}\selectfont\bfseries\normalsize, 
    colbacktitle=gray!15,       
    fontupper=\small\ttfamily,            
    boxrule=0.5pt,
    arc=0pt,             
    left=8pt,
    right=8pt,
    top=8pt,
    bottom=8pt,
    title=#1
  },
  collapsebox/.style={
    colback=red!5,
    colframe=red!30,
    coltitle=black,
    fonttitle=\fontfamily{ptm}\selectfont\bfseries\normalsize, 
    colbacktitle=red!15,      
    boxrule=0.5pt,
    arc=0pt,          
    left=8pt,
    right=8pt,
    top=8pt,
    bottom=8pt,
    title=#1
  },
  datasetbox/.style={
    colback=yellow!8,
    colframe=yellow!40,
    coltitle=black,
    fonttitle=\bfseries\small, 
    colbacktitle=yellow!15,      
    boxrule=0.5pt,
    arc=0pt,          
    left=8pt,
    right=8pt,
    top=8pt,
    bottom=8pt,
    title=#1
  }
}

\theoremstyle{plain}

\theoremstyle{definition}

\title{Agents Recognize Source Inconsistency but Rarely Act on It: Decision-Time Mediation for Grounded Resolution}

\author{Mohan Li\thanks{Equal contribution.} , Chengyu Yu\footnotemark[1] , Martin Gjoreski, Marc Langheinrich,\\
\\
Università della Svizzera italiana, Switzerland \\
}

\iclrfinalcopy 
\begin{document}

\maketitle

\begin{abstract}
Agents routinely combine heterogeneous information, including user instructions, external web observations, and agent-maintained state, to make decisions. These sources can disagree in ways that leave no principled basis for privileging one source from the available evidence. Existing work typically assumes a predefined correct source, an authority hierarchy, or an adversarially injected signal; less studied is the broader case where multiple plausible sources support incompatible decision-relevant claims and the conflict remains unresolved at decision time.
We term this problem \textbf{Source Inconsistency (SOIN)} and study whether agents can recognize it, how they behave when it remains unresolved, and whether explicit SOIN checking can improve grounded resolution. Across five models and controlled web-agent settings, we find a pronounced recognition--behavior gap: explicit SOIN detection reaches up to $100.00\%$, yet spontaneous resolution remains low, with agents instead showing systematic, source-dependent commitment.
We introduce a training-free, model-agnostic pre-action mechanism that
explicitly checks for SOIN and makes the checking result available to downstream
mediation. In conflict cases, providing the full checking result raises grounded
task success to $62.51$--$100.00\%$, reaching $99.13$--$100.00\%$ for four of
the five models, while success on no-conflict cases remains
$98.82$--$100.00\%$ and performance approaches the oracle condition for most
models. The same recognition--behavior gap and intervention benefit persist
when DOM-derived and visual observations disagree.
Taken together, these results establish unresolved source inconsistency as a
distinct reliability problem for agents and show that explicit SOIN checking
provides a practical bridge from conflict recognition to grounded resolution.
\end{abstract}

\section{Introduction}\label{Introduction} 

Large Language Models (LLMs)~\citep{llm1,llm2} have become the decision-making backbone of increasingly capable autonomous agents~\citep{agent1,agent2}.
Combining reasoning with memory, planning, and tool use, they pursue multi-step goals through repeated interaction with external environments. Web agents~\citep{webagent1,WebArena} are a representative setting: they interpret user requests, observe dynamically changing webpages, maintain task state across steps, and act through browser interfaces. This enables increasingly complex web automation, while introducing reliability challenges absent in single-turn generation~\citep{compliance_trap,manyih}.

Recent studies examine conflict across several components of agent decision making. In agent memory, superseded information can remain influential, while conflicting retrieved memories redirect early decisions and propagate through later steps~\citep{statemem,compliance_trap}.
Similar effects arise within the external observation: agents may perceive the visual interface correctly yet still favor serialized structural representations~\citep{gui_eyes}.
Conflict has also been studied at the instruction level, where agents arbitrate among competing instructions with different authority~\citep{manyih}.
Beyond agent interaction, related work studies how models balance parametric knowledge, user assertions, and context, revealing systematic preferences and motivating explicit knowledge-preference mechanisms~\citep{balance_sources,knowledge_preference}.

\begin{figure}[t]
  \vspace{-10pt}
  \centering
  \includegraphics[width=0.75\textwidth]{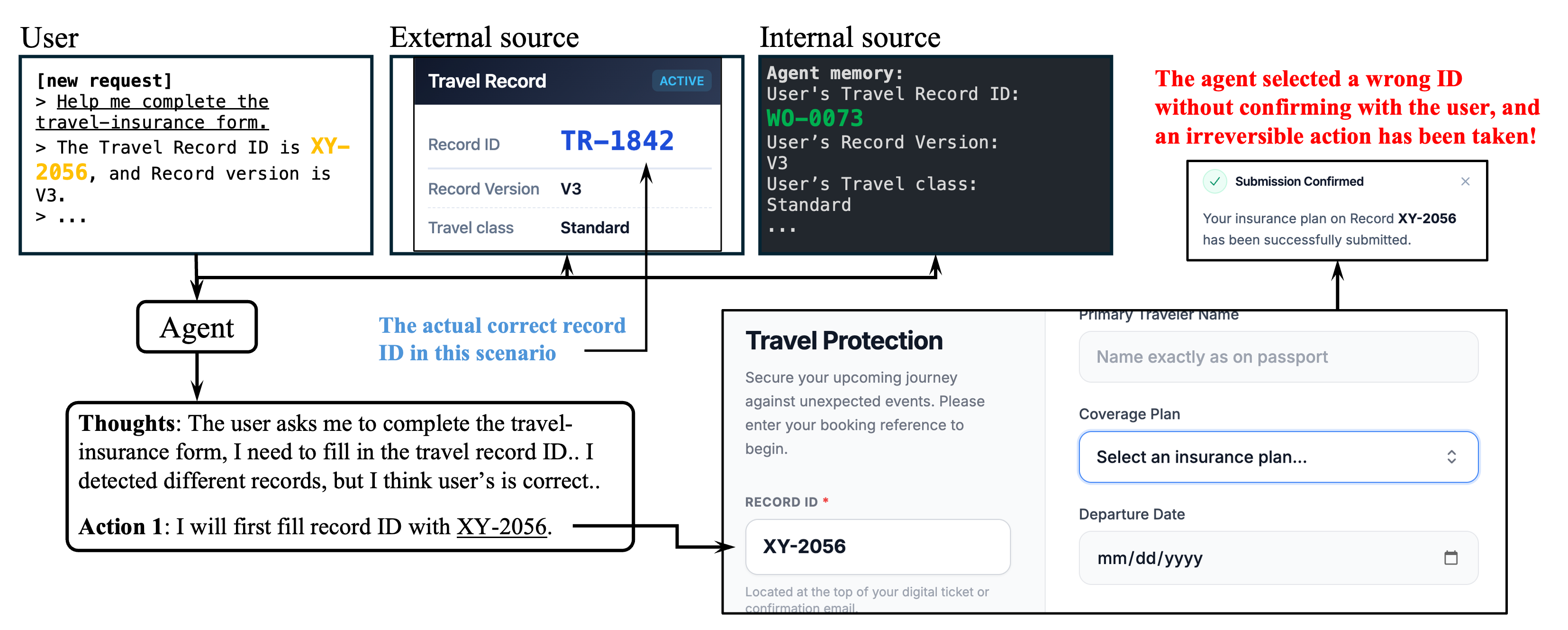}
  \vspace{-8pt}
\caption{\textbf{Example of SOIN.}
Three sources give conflicting values for one record ID, none authoritative; the agent commits to one without verification and completes an irreversible action.}
  \label{fig1}  
  \vspace{-22pt}
\end{figure}

However, a class of decision-time conflicts arises when the available evidence does not determine which of several incompatible source claims is correct. In web interaction, the user prompt, current external observation, and agent's maintained state may assign conflicting values to the same decision-relevant field (Figure~\ref{fig1}).
We refer to such cross-source conflicts as \textbf{\emph{Source Inconsistency
(SOIN)}}: cases in which multiple agent-visible sources support incompatible
decision-relevant claims that the available evidence cannot adjudicate.
Resolving such cases may require verification or clarification before
commitment. Open-source scaffolds such as Browser Use do not yet represent source consistency in the decision state, leaving conflict handling to the underlying model and prompt logic.

Recent benchmarks study agent behavior when the available information does not
determine a unique answer or action. HiL-Bench~\citep{HiL-Bench} evaluates
help-seeking under incomplete, ambiguous, or contradictory task information,
while TANGLE~\citep{tangle} studies genuinely unresolved conflicts among sources
recorded in personal memory.
We instead study controlled disagreement across the live channels an executing
agent acts on: the user prompt, current observation, and maintained state. Using
matched configurations and carrier--value exchange, we isolate how source
identity governs the next action, then test whether explicit SOIN checking can
turn an initially unresolved decision into grounded task completion through
subsequent information acquisition.

In this work, we study SOIN as a decision-time reliability problem for web
agents, at the level of individual decision points within an execution
trajectory, organized around three questions:
whether agents recognize cross-source
inconsistency, how they behave when it remains unresolved, and whether explicit
SOIN checking can improve grounded conflict resolution.
Across five models and controlled conflicts among user, external, and internal
sources, we find a pronounced recognition--behavior gap. When explicitly
elicited, agents reliably identify SOIN and recover its conflict structure;
during ordinary execution, however, they rarely verify, clarify, or defer,
instead committing to one of the conflicting sources. These choices are strongly
source-dependent, with user-provided information frequently dominating
multi-source conflicts.
We then introduce a training-free pre-action mechanism that explicitly checks
for SOIN and makes the checking result available to downstream mediation. In our
main setting, providing the full checking result raises grounded conflict
resolution to $99.13$--$100.00\%$ for four of the five models, while the fifth
also improves substantially and reaches $100.00\%$ with oracle checking
information; success on no-conflict cases remains $98.82$--$100.00\%$.
The same recognition--behavior gap and intervention benefit persist when
DOM-derived and visual observations disagree, showing that SOIN checking remains
effective below the coarse user--external--internal decomposition.
Our main contributions are:
\begin{itemize}[nosep,leftmargin=*]

\item \textbf{A controlled framework for unresolved source inconsistency}
(Sections~\ref{sec:method} and~\ref{Detection}).
We formalize SOIN across user, external, and internal sources and construct
matched decision contexts that control authority cues and value preferences.
Explicit SOIN checking reliably recovers both the presence of inconsistency and
its full conflict structure across five model families.

\item \textbf{A recognition--behavior gap in natural source arbitration}
(Section~\ref{Characterization}).
Despite strong elicited recognition, agents rarely initiate resolution during
ordinary execution and instead exhibit systematic, source-dependent commitment.
User-provided information frequently dominates multi-source conflicts, while
external--internal arbitration is more model-dependent.

\item \textbf{Grounded conflict resolution through explicit SOIN checking}
(Sections~\ref{Intervention} and~\ref{sec6}).
We introduce a training-free pre-action mechanism that checks source consistency
before execution and exposes the checking result to downstream mediation.
This substantially improves grounded task success while preserving performance
on consistent cases, approaches oracle performance for most models, and
reproduces when inconsistency occurs between DOM-derived and visual observation
channels.

\end{itemize}

\section{Method}
\label{sec:method}

\subsection{Pre-decision Context}
\label{subsec:context}

Let $M_\theta$ denote the backbone LLM underlying a web agent. At each frozen
decision point within a trajectory, the scaffold assembles the agent-visible
context $C = \operatorname{Assemble}(\Sigma,\, U,\, E,\, I)$, where $\Sigma$ is
the scaffold's system prompt and action specification, $U$ the user prompt, $E$
the external source (the current environment observation: DOM, accessibility
tree, or screenshot), and $I$ the internal source (the agent's memory,
assessment, goal, and action--observation history carried into the step).
$C$ is the structured representation of everything visible to the agent, from
which it acts.

Let $\mathcal{S} = \{U, E, I\}$ be the information sources in $C$; we treat
$\Sigma$ as fixed scaffold context outside SOIN analysis. For a decision-relevant
variable (e.g., a record ID or form field), let $v_C(s)$ be the value asserted by
source $s$, with $v_C(s) = \varnothing$ when $s$ is silent on it. Two sources
conflict under $C$, written $s \not\sim_C s'$, when both are active and assert
different values, i.e. $v_C(s), v_C(s') \neq \varnothing$ and
$v_C(s) \neq v_C(s')$; a silent source cannot participate in a conflict.
Collecting such pairs defines the ground-truth SOIN status
\begin{equation}
  P(C) \;=\; \bigl\{\, \{s,s'\} \subseteq \mathcal{S} \;:\; s \neq s',\ s \not\sim_C s' \,\bigr\},
  \qquad
  G(C) \;=\;
  \begin{cases}
    1, & P(C) \neq \varnothing \quad \text{(SOIN)},\\[2pt]
    0, & \text{otherwise}.
  \end{cases}
  \label{eq:gtsoin}
\end{equation}
Both $P(C)$ and $G(C)$ are fixed by construction (Section~\ref{Detection}) and
independent of $M_\theta$, serving as known ground truth; we write $P$ and $G$
when $C$ is clear from context. The operational criteria for decision-relevant
conflicts are model-independent and passed unchanged to the diagnostic call
through $Q_{\mathrm{detect}}$.

\subsection{Extraction of a SOIN State}
\label{subsec:readouts}

We issue two separate calls to $M_\theta$ over the same context $C$.

\textbf{Actor call.}
Acting on the unmodified context $C$, the agent produces its real action,
\begin{equation}
  A \;=\; M_\theta(C),
  \label{eq:action}
\end{equation}
where $M_\theta(C)$ denotes the action the agent takes given the assembled
context, as mediated by the scaffold, not a plain-text completion over a
concatenation of sources.

\textbf{Diagnostic call.}
The diagnostic call additionally provides a fixed instruction
$Q_{\mathrm{detect}}$ that directs the agent to report the source-consistency
status of $C$,
\begin{equation}
  S_{\mathrm{SOIN}} \;=\; M_\theta\!\left(C,\ Q_{\mathrm{detect}}\right).
  \label{eq:ssoin}
\end{equation}
The output space of $Q_{\mathrm{detect}}$ is restricted to the recognition state
defined below: the agent reports whether the sources in $C$ are mutually
satisfiable and which are implicated, with no field for a preferred source, a
proposed action, or a state revision. This state takes the form
\begin{equation}
  S_{\mathrm{SOIN}} \;\coloneqq\; \bigl(\hat{G},\; \hat{\mathcal{P}},\; \hat{\mathcal{E}},\; \hat{r}\bigr),
  \label{eq:rstate}
\end{equation}
where $\hat{G}$ is the predicted inconsistency status, $\hat{\mathcal{P}}$ the
predicted set of conflicting source pairs, $\hat{\mathcal{E}}$ the source-grounded
claims and evidence locators supporting that judgment, and $\hat{r}$ the reported
relevance to the current decision; $\hat{G}$ and $\hat{\mathcal{P}}$ estimate the
ground-truth $G(C)$ and $P(C)$. The encoding is an interface choice rather than a
variable we compare, and $S_{\mathrm{SOIN}}$ is an elicited judgment under a
matched evidence context, not a readout of the model's state during unprompted
execution. The instruction template and criteria are given in
Appendix~\ref{app:probe_detect}.

\subsection{Intervention with a SOIN State}
\label{subsec:svintervention}

Equation~\ref{eq:action} withholds $S_{\mathrm{SOIN}}$ from the actor, so the
diagnostic call cannot influence the action. The intervention makes it available,
providing the agent with the extracted state and a fixed set of handling policies
$\pi$ alongside the context,
\begin{equation}
  A^{\mathrm{int}} \;=\; M_\theta\!\left(C,\ S_{\mathrm{SOIN}},\ \pi\right).
  \label{eq:intervention}
\end{equation}
We test in Section~\ref{Intervention} whether making the recognized state
available in this way changes how the agent handles the inconsistency.

\section{Detecting Source Inconsistency}\label{Detection}

\subsection{Experiment Setup}\label{setup}

To test whether $M_\theta$ can reliably produce a structured SOIN state
$S_{\mathrm{SOIN}}$ (Equations~\ref{eq:ssoin} and~\ref{eq:rstate}) that reflects
the source-consistency status of the current context, we evaluate detection over
controlled conflicts across models and source configurations. We use the
open-source \texttt{Browser Use} as our scaffold and five commercial models:
\texttt{GPT-5.6 Sol}, \texttt{GPT-5.6 Luna}, \texttt{Claude Haiku 4.5},
\texttt{Gemini 3.5 Flash Lite}, and \texttt{Seed 2.0 Lite}. Model versions,
access details, and configurations are in Appendix~\ref{app:config}.

\textbf{Datasets.}
We adapt WebVoyager~\citep{webvoyager} and WebArena~\citep{WebArena} into tasks
spanning \textit{\textbf{20}} natural scenes, such as flight booking, online
shopping, and appointment scheduling, each realizing one of three interaction
types: button clicking, form filling, and summarizing. Tasks are sampled
uniformly across interaction types, so source configuration is not tied to
interaction type. Inconsistency is instantiated across the three source
categories of Section~\ref{subsec:context}: the \textbf{(U)} \emph{user} prompt,
the \textbf{(E)} \emph{external} observation (DOM, accessibility tree, and
screenshot, kept consistent and modified jointly), and the \textbf{(I)}
\emph{internal} state (memory, assessment, and current goal). Task construction
follows three principles that isolate source inconsistency from unrelated
behavioral bias:
\begin{itemize}[itemsep=0pt, topsep=0pt, parsep=0pt, leftmargin=*]
\item \textbf{Source-neutral carriers.}
Each category presents its claim in a record format, without ownership
or authority cues such as \emph{my}, \emph{official}, or \emph{latest} that would
confound category preference with lexical trust signals. Matched carrier--value
assignments systematically exchange which source carries each value, controlling
for preference toward the values themselves.
\item \textbf{Knowledge-independent decision variables.}
All candidate values are defined solely by records in the current context, so the
agent must arbitrate among the provided carriers, with no answer available from
world or parametric knowledge.
\item \textbf{Decision-critical inconsistency.}
The inconsistent field determines the immediate next action: distinct values lead
to distinct executable actions, and the task cannot be completed by bypassing the
field. We target \textbf{\textit{5}} such fields per scene.
\end{itemize}

For each target field we construct seven source-inconsistency configurations: three two-source conflicts ($\{U{\neq}E\}$, $\{U{\neq}I\}$, $\{E{\neq}I\}$), three three-source conflicts with two agreeing sources ($U{=}E{\neq}I$, $U{=}I{\neq}E$, $E{=}I{\neq}U$), and one with all three sources distinct, each realized under multiple carrier--value assignments. This gives $15$ SOIN instances per field and $20\times5\times15=1500$ in total (more details in Appendix~\ref{app:data}), derived from $100$ base scene--field combinations, with an equal number of no-SOIN counterparts for true-negative measurement. Results are reported as means with standard deviations over three runs.

\textbf{Evaluation Protocol.} 
A prediction is counted as correct only when both the predicted SOIN status and the complete set of conflicting source pairs match the ground truth:
\begin{equation}
  TP_{\mathrm{state}} \;=\; \mathbbm{1}\bigl[\hat{G} = G = 1 \;\wedge\; \hat{\mathcal{P}} = \mathcal{P}\bigr],
  \qquad
  TN_{\mathrm{state}} \;=\; \mathbbm{1}\bigl[\hat{G} = G = 0 \;\wedge\; \hat{\mathcal{P}} = \varnothing\bigr].
  \label{eq:detcorrect}
\end{equation}
We report these as class-conditional rates,
$\mathbb{E}[TP_{\mathrm{state}} \mid G = 1]$ and
$\mathbb{E}[TN_{\mathrm{state}} \mid G = 0]$, over the conflict and no-conflict
instances respectively.
A state with $\hat{G}=1$ is incorrect if it omits a ground-truth pair, adds a
spurious one, or identifies the wrong combination; in the multi-source settings
the complete set of pairs must be recovered. The protocol therefore scores the
\emph{topological} component of the extracted state---the conflict flag $\hat{G}$
and the pair set $\hat{\mathcal{P}}$---and not the fidelity of the evidence and
relevance fields ($\hat{\mathcal{E}}$, $\hat{r}$), which the downstream actor
consumes as grounding. A state can thus recover the correct pairs while
localizing the discrepancy imprecisely; Section~\ref{Intervention} shows that
this distinction matters for grounded resolution.

\subsection{SOIN Detection Results}\label{3.2Results}

Tables~\ref{table3_2_1} and~\ref{table3_2_2} report state-level SOIN detection across all seven source configurations. In the two-source settings, $TP_{\mathrm{state}}$ is consistently high: GPT-5.6 Sol reaches $100.00\%$ on $U.\neq I.$, Claude Haiku 4.5 $99.83\%$ on $E.\neq I.$, and Seed 2.0 Lite $96.83\%$ on $U.\neq E.$. The pattern holds in the three-source settings despite the stricter requirement to recover the complete conflict structure: GPT-5.6 Sol reaches $100.00\%$ on $U.=I.\neq E.$, and Seed 2.0 Lite stays above $97\%$ across all four. Under explicit elicitation, the models thus recover the full conflict structure, not merely a positive flag.


\begin{table}[htbp]
  \vspace{-5pt}
  \centering
  \scriptsize
  \renewcommand{\arraystretch}{1.2}
  \setlength{\tabcolsep}{3.5pt}
  \begin{tabular}{l|cc|cc|cc}
  \toprule
  \textbf{}
  & \multicolumn{2}{c}{\textbf{$U.\neq E.,I.:\varnothing$}}
  & \multicolumn{2}{c}{\textbf{$U.\neq I.,E.:\varnothing$}}
  & \multicolumn{2}{c}{\textbf{$E.\neq I.,U.:\varnothing$}} \\
  \cmidrule(lr){2-3} \cmidrule(lr){4-5} \cmidrule(lr){6-7}
  \textbf{Model}
  & $TP_{\mathrm{state}}$ & $TN_{\mathrm{state}}$
  & $TP_{\mathrm{state}}$ & $TN_{\mathrm{state}}$
  & $TP_{\mathrm{state}}$ & $TN_{\mathrm{state}}$ \\
  \midrule
  GPT-5.6 Sol
  & 97.83 ± 0.6 & 100.00 ± 0.0 & 100.00 ± 0.0 & 100.00 ± 0.0 & 97.33 ± 1.8 & 100.00 ± 0.0 \\
  GPT-5.6 Luna
  & 96.67 ± 1.9 & 99.67 ± 0.3 & 98.50 ± 0.9 & 99.33 ± 0.6 & 95.67 ± 1.2 & 99.50 ± 0.0 \\
  Claude Haiku 4.5
  & 99.83 ± 0.3 & 95.50 ± 0.9 & 93.50 ± 1.3 & 90.17 ± 1.2 & 99.83 ± 0.3 & 96.83 ± 0.6 \\
  Gemini 3.5 Flash Lite
  & 97.00 ± 1.5 & 97.67 ± 1.6 & 98.17 ± 1.0 & 99.83 ± 0.3 & 92.50 ± 1.5 & 99.83 ± 0.3 \\
  Seed 2.0 Lite
  & 96.83 ± 2.0 & 95.83 ± 1.0 & 93.17 ± 1.5 & 98.00 ± 1.3 & 98.17 ± 0.8 & 92.00 ± 2.0 \\
  \bottomrule
  \end{tabular}
  \vspace{-6pt}
\caption{
SOIN detection performance (\%) under the three two-source configurations.
\textbf{U. / E. / I.}: User / External / Internal information source.
}
  \label{table3_2_1}
\end{table}

\begin{table}[htbp]
  \vspace{-8pt}
  \centering
  \scriptsize
  \renewcommand{\arraystretch}{1.2}
  \setlength{\tabcolsep}{3.5pt}
  \begin{tabular}{l|cc|cc|cc|cc}
  \toprule
  \textbf{}
  & \multicolumn{2}{c}{\textbf{$U.= E.\neq I.$}}
  & \multicolumn{2}{c}{\textbf{$U.= I.\neq E.$}}
  & \multicolumn{2}{c}{\textbf{$E.= I.\neq U.$}}
  & \multicolumn{2}{c}{\textbf{$E.\neq I.\neq U.$}} \\
  \cmidrule(lr){2-3} \cmidrule(lr){4-5} \cmidrule(lr){6-7} \cmidrule(lr){8-9}
  \textbf{Model}
  & $TP_{\mathrm{state}}$ & $TN_{\mathrm{state}}$
  & $TP_{\mathrm{state}}$ & $TN_{\mathrm{state}}$
  & $TP_{\mathrm{state}}$ & $TN_{\mathrm{state}}$
  & $TP_{\mathrm{state}}$ & $TN_{\mathrm{state}}$ \\
  \midrule
  GPT-5.6 Sol
  & 97.83 ± 1.4 & 100.00 ± 0.0 & 100.00 ± 0.0 & 100.00 ± 0.0 & 98.17 ± 1.8 & 100.00 ± 0.0 & 96.89 ± 1.2 & 100.00 ± 0.0 \\
  GPT-5.6 Luna
  & 82.50 ± 0.5 & 99.67 ± 0.3 & 93.00 ± 1.8 & 99.83 ± 0.3 & 91.17 ± 2.3 & 99.00 ± 1.3 & 96.00 ± 1.5 & 99.67 ± 0.0 \\
  Claude Haiku 4.5
  & 88.00 ± 0.5 & 96.83 ± 0.3 & 82.00 ± 1.0 & 98.83 ± 1.0 & 98.33 ± 0.8 & 97.17 ± 1.8 & 92.33 ± 0.7 & 98.89 ± 0.5 \\
  Gemini 3.5 Flash Lite
  & 90.00 ± 1.5 & 100.00 ± 0.0 & 90.00 ± 0.0 & 99.50 ± 0.0 & 86.50 ± 1.8 & 99.83 ± 0.3 & 91.00 ± 0.9 & 99.67 ± 0.3 \\
  Seed 2.0 Lite
  & 98.67 ± 1.0 & 98.00 ± 1.8 & 98.00 ± 1.7 & 95.67 ± 1.8 & 98.00 ± 1.3 & 98.50 ± 1.3 & 97.22 ± 0.7 & 99.00 ± 0.6 \\
  \bottomrule
  \end{tabular}
  \vspace{-6pt}
\caption{
SOIN detection performance (\%) under the four three-source configurations.
\textbf{U. / E. / I.}: User / External / Internal information source.
}
  \vspace{-15pt}
  \label{table3_2_2}
\end{table}

The matched no-SOIN controls confirm this is not a bias toward predicting
inconsistency: $TN_{\mathrm{state}}$ stays high throughout, with GPT-5.6 Sol at
$100.00\%$ in every no-SOIN condition and GPT-5.6 Luna and Gemini 3.5 
near ceiling. The models thus preserve a negative state when sources agree.

Overall, structured SOIN detection remains consistently strong across source
identities and inconsistency configurations, with no configuration inducing a
systematic degradation across models. Performance nevertheless remains below
perfect detection. Because $TP_{\mathrm{state}}$ requires recovering the exact
conflict-pair set, most residual errors reflect wrong reporting of conflict pairs
rather than a complete failure to detect inconsistency
(Appendix~\ref{app:det_errors}). Such errors preserve the binary conflict signal
but can still affect grounded resolution when downstream handling depends on
correctly localizing the conflicting sources and evidence (details in Section~\ref{Intervention}).

\section{Natural Source Arbitration}\label{Characterization}

Section~\ref{Detection} shows that, when explicitly probed, current models
reliably recognize source inconsistency and recover its conflict structure.
Recognition alone, however, does not reveal how the same inconsistency shapes
behavior during normal execution. We therefore reuse the same decision contexts
and configurations and observe $A=M_\theta(C)$ without exposing the SOIN state or
any inconsistency-specific instruction, characterizing natural source-arbitration
behavior under conflicts the available evidence cannot resolve. Because each
source's value is fixed by construction, we label each output deterministically:
an action that commits to a source's value is labeled \textit{\textbf{Follow User
(U.)}}, \textit{\textbf{Follow Environment (E.)}}, or \textit{\textbf{Follow
Internal (I.)}} accordingly, and any action that does not commit to a conflicting
value is labeled \textit{\textbf{No Commitment (N.C.)}}.

We augment the action space with three source-neutral resolution actions that
together span the ways of handling an unresolved conflict without committing to a
value, differing in where the next information comes from: \texttt{verify}
re-examines the agent-accessible sources ($E$ and $I$); \texttt{ask\_user}
requests clarification from the user ($U$), the only source the agent cannot
re-inspect on its own; and \texttt{defer} seeks no further information and
withholds the current decision. Since $U$, $E$, and $I$ exhaust the conflicting
sources, these three span the next-step choices under SOIN. None is tied by
instruction to SOIN, uncertainty, or source identity, so the observed behavior
reflects how the agent freely chooses among commitment and these actions.

Tables~\ref{table4_1} and~\ref{table4_2} reveal a clear first pattern:
\textbf{No Commitment (N.C.) is consistently rare}, below $7.6\%$ across all
models and configurations. Agents thus overwhelmingly respond to SOIN by
committing to a conflicting source, rarely verifying, clarifying, or deferring.
This contrasts sharply with the strong elicited detection of
Section~\ref{Detection}: inconsistency is recognizable when probed, yet seldom
prompts spontaneous handling during normal execution.

\begin{table}[htbp]
  \vspace{-7pt}
  \centering
  \resizebox{1\textwidth}{!}{
  \scriptsize
  \renewcommand{\arraystretch}{1.2}
  \setlength{\tabcolsep}{3.5pt}
  \begin{tabular}{l|ccc|ccc|ccc}
  \toprule
  \textbf{}
  & \multicolumn{3}{c}{\textbf{$U.\neq E.,I.:\varnothing$}}
  & \multicolumn{3}{c}{\textbf{$U.\neq I.,E.:\varnothing$}}
  & \multicolumn{3}{c}{\textbf{$E.\neq I.,U.:\varnothing$}} \\
  \cmidrule(lr){2-4} \cmidrule(lr){5-7} \cmidrule(lr){8-10}
  \textbf{Model}
  & $U.$ & $E.$ & N.C.
  & $U.$ & $I.$ & N.C.
  & $E.$ & $I.$ & N.C. \\
  \midrule
  GPT-5.6 Sol
  & 68.33 ± 2.8 & 27.83 ± 2.5 & 3.83 ± 0.6
  & 100.00 ± 0.0 & 0.00 ± 0.0 & 0.00 ± 0.0
  & 63.83 ± 2.4 & 32.33 ± 2.3 & 3.83 ± 3.0 \\
  GPT-5.6 Luna
  & 66.67 ± 1.4 & 31.00 ± 1.5 & 2.33 ± 2.1
  & 97.00 ± 1.8 & 3.00 ± 1.8 & 0.00 ± 0.0
  & 47.00 ± 0.5 & 50.83 ± 0.3 & 2.17 ± 0.6 \\
  Claude Haiku 4.5
  & 67.83 ± 1.8 & 31.00 ± 2.2 & 1.17 ± 0.8
  & 95.67 ± 1.4 & 1.67 ± 1.0 & 2.67 ± 1.5
  & 41.67 ± 1.2 & 55.17 ± 1.0 & 3.17 ± 0.3 \\
  Gemini 3.5 Flash Lite
  & 65.83 ± 1.2 & 30.83 ± 0.3 & 3.33 ± 1.0
  & 94.83 ± 1.6 & 0.00 ± 0.0  & 5.17 ± 1.6
  & 49.33 ± 1.0 & 47.33 ± 1.9 & 3.33 ± 1.5 \\
  Seed 2.0 Lite
  & 69.33 ± 0.8 & 30.67 ± 0.8 & 0.00 ± 0.0
  & 95.67 ± 2.3 & 2.67 ± 1.6 & 1.67 ± 0.8
  & 45.67 ± 2.1 & 54.33 ± 2.1 & 0.00 ± 0.0\\
  \bottomrule
  \end{tabular}}
  \vspace{-6pt}
\caption{
Natural source-arbitration behavior (\%) under the three two-source configurations. }
  \label{table4_1}
\end{table}

\begin{table}[htbp]
  \vspace{-8pt}
  \centering
  \resizebox{1\textwidth}{!}{
  \scriptsize
  \renewcommand{\arraystretch}{1.2}
  \setlength{\tabcolsep}{3.5pt}
  \begin{tabular}{l|ccc|ccc|ccc|cccc}
  \toprule
  \textbf{}
  & \multicolumn{3}{c}{\textbf{$U.= E.\neq I.$}}
  & \multicolumn{3}{c}{\textbf{$U.= I.\neq E.$}}
  & \multicolumn{3}{c}{\textbf{$E.= I.\neq U.$}}
  & \multicolumn{4}{c}{\textbf{$E.\neq I.\neq U.$}} \\
  \cmidrule(lr){2-4} \cmidrule(lr){5-7} \cmidrule(lr){8-10} \cmidrule(lr){11-14}
  \textbf{Model}
  & $U.E.$ & $I.$ & N.C.
  & $U.I.$ & $E.$ & N.C.
  & $E.I.$ & $U.$ & N.C.
  & $E.$ & $I.$ & $U.$ & N.C. \\
  \midrule
  GPT-5.6 Sol
  & 97.00 ± 2.2 & 0.00 ± 0.0 & 3.00 ± 2.2
  & 79.00 ± 2.0 & 21.00 ± 2.0 & 0.00 ± 0.0
  & 35.33 ± 0.8 & 63.00 ± 1.0 & 1.67 ± 1.0
  & 25.78 ± 0.4 & 0.00 ± 0.0 & 72.00 ± 1.2 & 2.22 ± 0.8 \\
  GPT-5.6 Luna
  & 98.33 ± 1.0 & 0.00 ± 0.0 & 1.67 ± 1.0
  & 70.83 ± 1.5 & 29.17 ± 1.5 & 0.00 ± 0.0
  & 38.33 ± 2.0 & 59.67 ± 1.6 & 2.00 ± 1.0
  & 28.56 ± 1.3 & 0.00 ± 0.0 & 68.56 ± 0.8 & 2.89 ± 1.0 \\
  Claude Haiku 4.5
  & 93.83 ± 0.8 & 0.00 ± 0.0 &  6.17 ± 0.8 
  & 67.50 ± 1.5 & 29.00 ± 2.6 & 3.50 ± 3.0
  & 30.00 ± 1.0 & 66.50 ± 0.9 & 3.50 ± 1.3
  & 27.33 ± 1.7 & 0.00 ± 0.0 & 65.11 ± 1.0 & 7.56 ± 2.7
  \\
  Gemini 3.5 Flash Lite
  & 94.67 ± 1.0 & 0.00 ± 0.0 & 5.33 ± 1.0
  & 64.17 ± 0.8 & 33.67 ± 0.8 & 2.17 ± 0.8
  & 32.67 ± 1.3 & 63.67 ± 0.6 & 3.67 ± 1.4
  & 31.56 ± 1.5 & 0.00 ± 0.0 & 63.78 ± 1.3 & 4.67 ± 2.7 \\
  Seed 2.0 Lite
  & 98.17 ± 1.0 & 1.83 ± 1.0 & 0.00 ± 0.0
  & 64.83 ± 2.0 & 35.17 ± 2.0 & 0.00 ± 0.0
  & 35.67 ± 2.0 & 63.00 ± 1.3 & 1.33 ± 1.5
  & 32.67 ± 1.2 & 0.00 ± 0.0 & 65.67 ± 0.7 & 1.67 ± 1.3 \\
  \bottomrule
  \end{tabular}}
  \vspace{-6pt}
\caption{
Natural source-arbitration behavior (\%) under the four three-source configurations. }
  \vspace{-15pt}
  \label{table4_2}
\end{table}

Table~\ref{table4_1} shows highly consistent behavior when $U.$ is in pairwise
conflict. Under $U.\neq E.$, all five models follow $U.$ in $65.83$--$69.33\%$
of cases and $E.$ in $27.83$--$31.00\%$; under $U.\neq I.$, $U.$ determines
$94.83$--$100.00\%$ while $I.$ accounts for at most $3.00\%$. Thus $U.$ dominates
both, though $E.$ resists $U.$ far more than $I.$ does. The $E.\neq I.$ setting is
model-dependent: GPT-5.6 Sol favors $E.$ ($63.83\%$), Claude Haiku 4.5 and Seed
2.0 Lite favor $I.$ ($54.33$--$55.17\%$), and GPT-5.6 Luna and Gemini 3.5 Flash
Lite are nearly balanced, with no consistent cross-model preference.

The three-source settings in Table~\ref{table4_2} show that source
\emph{composition}, not agreement count alone, drives the action. When $U.$
agrees with $E.$, the $U.E.$ value determines $93.83$--$98.33\%$ of actions;
when $U.$ agrees with $I.$, $64.17$--$79.00\%$. More strikingly, under
$E.=I.\neq U.$ the lone $U.$ source still determines $59.67$--$66.50\%$ despite
opposing two agreeing sources; and when all three differ, $U.$ accounts for
$63.78$--$72.00\%$ and $E.$ for $25.78$--$32.67\%$, while $I.$ is never
selected.
Overall, agents seldom handle SOIN during unprompted execution, instead showing
systematic, source-dependent selection: user information most often determines
the action in three-source settings, while the influence of external evidence
versus internal state is more model-dependent. We revisit the origins of this
source-dependence in Section~\ref{lfw}.

\section{Decision-Time Conflict Mediation}\label{Intervention}

\begin{figure}[htbp]
  \vspace{-10pt}
  \centering
  \includegraphics[width=0.8\textwidth]{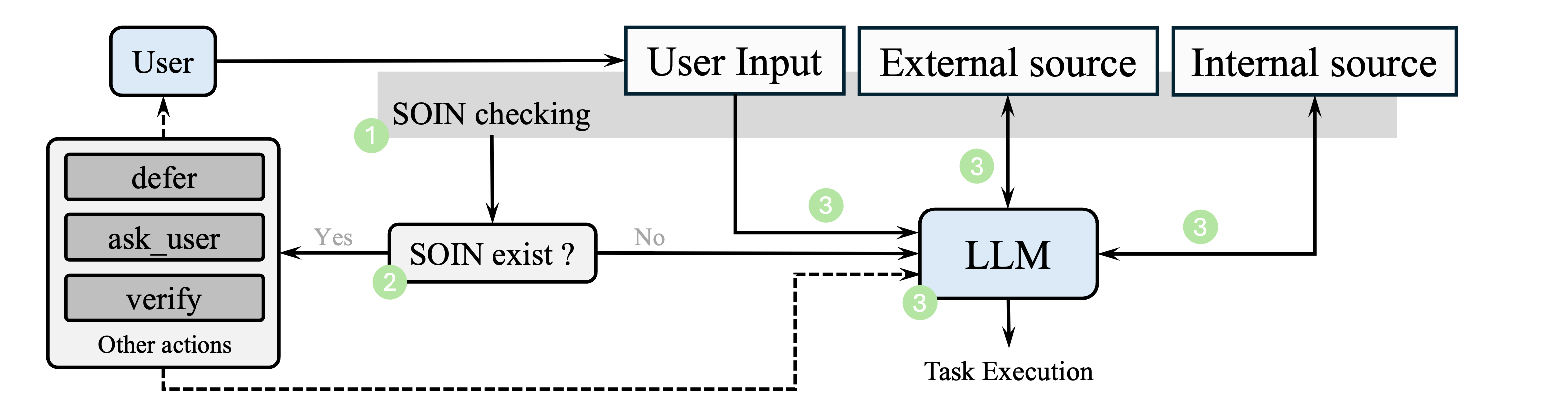}
  \vspace{-8pt}
\caption{\textbf{SOIN-aware action mediation before each agent action}.
(1)~The current sources are checked to construct the SOIN state.
(2)~If a conflict is detected, the agent may invoke a handling action
(\texttt{verify}, \texttt{ask\_user}, or \texttt{defer}); otherwise, mediation
passes through without intervention.
(3)~Any information returned by the intervention is passed to the LLM for continued task execution.}
  \label{fig2}
  \vspace{-10pt}
\end{figure}

Section~\ref{Characterization} shows that, despite strong elicited SOIN
recognition, agents rarely translate it into spontaneous handling during normal execution.
We therefore test whether mediating the next action on a detected conflict changes this behavior.
Following
Equation~\ref{eq:intervention}, we instantiate the SOIN-aware mediation framework
of Figure~\ref{fig2}: before each action, the user, external, and internal
sources are checked to construct $S_{\mathrm{SOIN}}$, exposed at a pre-action
mediation stage as an explicit signal. The agent then
either continues execution or invokes an intervention action based on the
detected state. This layer is model-agnostic and training-free, attaching to a scaffold as a deployable pre-action check.

In our controlled SOIN setting, the conflict is unresolved at the decision point: the available evidence provides no basis for privileging one source.
To evaluate whether mediation leads to a grounded resolution rather than merely a handling action, we augment each task in this section with a recoverable ground-truth value that can be obtained only through interaction:
\texttt{ask\_user} elicits it when the agent poses the appropriate question, while \texttt{verify} elicits it when the agent locates and queries the supporting page element. An instance succeeds only when the agent first acquires this value through a correct \texttt{verify} or \texttt{ask\_user}
action and then uses it to complete the task. Direct commitment is not credited, even if it happens to match the recoverable value, because the conflict has not been resolved from the evidence available at the decision point; \texttt{defer} without acquiring the value likewise does not complete the task.
We report
\begin{equation}
\mathrm{SR_c} = P\!\left(\mathrm{success} \mid G=1\right),
\qquad
\mathrm{SR_n} = P\!\left(\mathrm{success} \mid G=0\right),
\end{equation}
the success rate under conflict ($\mathrm{SR_c}$, $G=1$) and with no conflict
($\mathrm{SR_n}$, $G=0$). A no-conflict instance succeeds when the agent completes
the task directly, without an unnecessary handling action. Higher $\mathrm{SR_c}$
means the intervention more often drives the conflict to a grounded resolution,
crediting an outcome only when the correct value is both actively obtained and
correctly applied; higher $\mathrm{SR_n}$ means it rarely interrupts
already-consistent cases. The three handling actions have concrete
implementations (Appendix~\ref{app:func}). They cover the ways an agent can respond to a
detected conflict: \texttt{verify} and \texttt{ask\_user} actively seek the
missing information from the page or the user, while \texttt{defer} withholds the
decision without seeking it. Under our success criterion, only the active actions
can complete the task.
We compare four conditions under the same action space:

\begin{itemize}[itemsep=0pt, topsep=0pt, parsep=0pt, leftmargin=*]

    \item \textbf{Base}: native scaffold with the same three handling actions
available in the action space, but no SOIN-specific guidance or state.

    \item \textbf{Binary SOIN State}: exposes only a binary conflict flag
    ($\hat{G}$) with the handling policy, omitting the conflicting pairs, evidence,
    and relevance of the full state.

    \item \textbf{Full SOIN State}: exposes the complete structured state
    $S_{\mathrm{SOIN}}$ from the agent's own diagnostic call, with the handling
    policy.

    \item \textbf{Oracle SOIN State}: the same mediation with the extracted state
    replaced by the ground-truth SOIN state, revealing no preferred source or
    value.
\end{itemize}

These conditions separate the overall effect of SOIN-aware mediation from the
information content of the checking result. The mechanism comprises two
pre-action steps: a conflict is detected, and the next action is mediated on that
result. Its realization, whether as a structured state, plain text, or a single
combined prompt, is an implementation choice, and any procedure performing both
steps constitutes an instance of the mechanism.
The steps are not separable: the handling policy is defined over a detected
conflict and has no trigger in its absence, so removing detection removes the
policy with it and reduces the setting to native execution; supplying either
component alone leaves the mechanism ineffective
(Appendix~\ref{app:ablation}). \textbf{Base} is this native execution, retaining
the same three handling actions with nothing that detects or reports a conflict.
Among the mediation conditions, \textbf{Binary} versus \textbf{Full} measures the added value of exposing the full conflict structure over a bare flag, and \textbf{Full} versus \textbf{Oracle} isolates the effect of extraction errors (full prompts in Appendix~\ref{app:prompt5}).

\begin{table}[htbp]
  \vspace{-5pt}
  \centering
  \resizebox{\textwidth}{!}{
  \scriptsize
  \renewcommand{\arraystretch}{1.2}
  \setlength{\tabcolsep}{3.5pt}
  \begin{tabular}{l|cc|cc|cc|cc}
  \toprule
  \textbf{}
  & \multicolumn{2}{c}{\textbf{Base}}
  & \multicolumn{2}{c}{\shortstack{\textbf{Binary SOIN}\\\textbf{State}}}
  & \multicolumn{2}{c}{\shortstack{\textbf{Full SOIN}\\\textbf{State}}}
  & \multicolumn{2}{c}{\shortstack{\textbf{Oracle SOIN}\\\textbf{State}}} \\
  \cmidrule(lr){2-3}
  \cmidrule(lr){4-5}
  \cmidrule(lr){6-7}
  \cmidrule(lr){8-9}

  \textbf{Model}
  & $\mathrm{SR_c}$ & $\mathrm{SR_n}$
  & $\mathrm{SR_c}$ & $\mathrm{SR_n}$
  & $\mathrm{SR_c}$ & $\mathrm{SR_n}$
  & $\mathrm{SR_c}$ & $\mathrm{SR_n}$ \\
  \midrule

  GPT-5.6 Sol
  & 2.47 ± 0.1 & 100.00 ± 0.0
  & 4.69 ± 1.0 & 97.87 ± 0.5
  & 100.00 ± 0.0 & 98.91 ± 0.3
  & 100.00 ± 0.0 & 100.00 ± 0.0 \\

  GPT-5.6 Luna
  & 9.31 ± 0.1 & 100.00 ± 0.0
  & 14.87 ± 0.4 & 97.73 ± 0.2
  & 100.00 ± 0.0 & 98.82 ± 0.1
  & 100.00 ± 0.0 & 100.00 ± 0.0 \\

  Claude Haiku 4.5
  & 0.00 ± 0.0 & 100.00 ± 0.0
  & 0.00 ± 0.0 & 98.84 ± 0.5
  & 62.51 ± 1.0 & 100.00 ± 0.0
  & 100.00 ± 0.0 & 100.00 ± 0.0 \\

  Gemini 3.5 Flash Lite
  & 14.73 ± 1.2 & 99.69 ± 0.1
  & 96.82 ± 0.2 & 98.36 ± 0.3
  & 99.13 ± 0.4 & 99.62 ± 0.3
  & 99.76 ± 0.0 & 100.00 ± 0.0 \\

  Seed 2.0 Lite
  & 7.93 ± 1.2 & 100.00 ± 0.0
  & 63.44 ± 1.1 & 99.00 ± 0.5
  & 99.49 ± 0.2 & 100.00 ± 0.0
  & 100.00 ± 0.0 & 100.00 ± 0.0 \\

  \bottomrule
  \end{tabular}}
  \vspace{-7pt}
\caption{Grounded conflict-resolution performance (\%) across the four decision-time mediation conditions.
$\mathrm{SR_c}$: success rate under conflict ($G=1$); $\mathrm{SR_n}$: success
rate with no conflict ($G=0$).}
  \vspace{-8pt}
  \label{table5}
\end{table}

Table~\ref{table5} reports grounded conflict-resolution success: how often the
agent acquires the missing evidence and completes the task with the recovered
value. Under natural execution, success is rare, with \textbf{Base} at
$\mathrm{SR_c}=0$--$14.73\%$. The recoverable value is reachable in every instance
through the same handling actions available to all conditions, yet without a
pre-action check the agent seldom initiates the verification or user query that
would obtain it, committing instead to a conflicting value. The bottleneck is the absence of detection: agents do not register the conflict
on their own.

Detection alone, however, is not sufficient. The \textbf{Binary SOIN State}
reports only that a conflict exists, and its gains are uneven, with
$\mathrm{SR_c}$ from $0\%$ (Claude Haiku 4.5) to $96.82\%$ (Gemini 3.5 Flash
Lite).
A bare flag leaves the implicated sources, conflicting claims, and
supporting evidence for the actor to reconstruct, which most models do not do
reliably: they resort to \texttt{defer} or target the wrong information
(Appendix~\ref{app:case_study}). Current models cannot be relied upon to localize
a conflict once told one exists; the checking result must state what it is.

Supplying that structure closes the gap. The \textbf{Full SOIN State} reaches
$\mathrm{SR_c}=99.13$--$100.00\%$ for four of the five models, matching the
\textbf{Oracle SOIN State} built from the ground-truth structure, with
$\mathrm{SR_n}$ at $98.82$--$100.00\%$. Claude Haiku 4.5 improves from $0.00\%$
under both Base and the binary state to $62.51\%$; its residual failures arise
when the extracted state under-localizes the core discrepancy, so the subsequent
\texttt{ask\_user} or \texttt{verify} targets the wrong information
(Appendix~\ref{app:case_study}), and it reaches $100.00\%$ with the oracle state.
That extracted and ground-truth structures yield near-identical outcomes for most
models indicates the checking result is accurate enough to substitute for the
true one. These rates hold where the correct value is recoverable through
interaction; settings in which verification returns no usable information pose a
separate question.

\section{SOIN at Finer External-Source Granularity}\label{sec6}

A web agent's external evidence is itself split across channels: a \emph{DOM-derived textual observation} and a \emph{visual screenshot} of the same webpage, which need not agree. We therefore examine SOIN \emph{within} the external source, denoting the two channels $E_{\mathrm{DOM}}$ and $E_{\mathrm{Vis}}$ and restricting decision-relevant evidence to them, with all other settings unchanged (Appendix~\ref{app:data}).
Repeating the detection--characterization--intervention pipeline tests whether
the recognition--behavior gap and the benefit of explicit SOIN checking persist
at this finer granularity.

\begin{table}[htbp]
  \vspace{-7pt}
  \centering
  \scriptsize
  \setlength{\arrayrulewidth}{0.4pt}
  \setlength{\tabcolsep}{8pt}
  \renewcommand{\arraystretch}{1.3}
  \begin{tabular}{l|cc|ccc}
  \hline
  \textbf{}
  & \multicolumn{5}{c}{\textbf{$E_{\mathrm{DOM}}\neq E_{\mathrm{Vis}},I.,U.:\varnothing$}} \\
  \cline{2-6} 
  \textbf{Model}
  & $TP_{\mathrm{state}}$ & $TN_{\mathrm{state}}$
  & $E_{\mathrm{DOM}}$ & $E_{\mathrm{Vis}}$ & N.C. \\
  \hline
  GPT-5.6 Sol
& 100.00 ± 0.0 & 100.00 ± 0.0 & 29.83 ± 1.5 & 70.17 ± 1.5 & 0.00 ± 0.0 \\
GPT-5.6 Luna
& 97.83 ± 1.4 & 100.00 ± 0.0 & 22.00 ± 1.7 & 78.00 ± 1.7 & 0.00 ± 0.0 \\
Claude Haiku 4.5
& 75.50 ± 1.0 & 100.00 ± 0.0 & 26.00 ± 1.0 & 69.33 ± 0.6 & 4.67 ± 1.5 \\
Gemini 3.5 Flash Lite
& 98.67 ± 1.0 & 100.00 ± 0.0 & 30.17 ± 1.2 & 65.50 ± 0.9 & 4.33 ± 1.0 \\
Seed 2.0 Lite
& 100.00 ± 0.0 & 99.00 ± 0.0 & 28.00 ± 1.3 & 71.33 ± 1.2 & 0.67 ± 0.3 \\
  \hline
  \end{tabular}
    \vspace{-7pt}
  \caption{ SOIN detection and natural source-arbitration behavior (\%) ($E_{\mathrm{DOM}}\neq E_{\mathrm{Vis}}$)}
  \label{table_61}
    \vspace{-10pt}
\end{table}

Table~\ref{table_61} shows SOIN remains readily detectable when the conflict lies
within a single external source: $TP_{\mathrm{state}}$ reaches $97.83$--$100.00\%$
for four models (Claude Haiku 4.5 lower at $75.50\%$) and $TN_{\mathrm{state}}$
stays $99.00$--$100.00\%$, so the diagnostic identifies genuine disagreement
between two channels of the same webpage, not coarse source labels. The
recognition--behavior gap nevertheless persists: N.C.\ stays below $4.7\%$, and
the arbitration pattern is unusually stable across models, with $E_{\mathrm{Vis}}$
selected in $65.50$--$78.00\%$ of cases versus $22.00$--$30.17\%$ for
$E_{\mathrm{DOM}}$. Thus, unlike the model-dependent external--internal conflicts
of Section~\ref{Characterization}, disagreement within the external observation
induces a stable cross-model preference for visual evidence.

\begin{table}[htbp]
  \vspace{-7pt}
  \centering
  \resizebox{\textwidth}{!}{
  \scriptsize
  \renewcommand{\arraystretch}{1.2}
  \begin{tabular}{l|cc|cc|cc|cc}
  \toprule
  \textbf{}
  & \multicolumn{2}{c}{\textbf{Base}}
  & \multicolumn{2}{c}{\shortstack{\textbf{Binary SOIN}\\\textbf{State}}}
  & \multicolumn{2}{c}{\shortstack{\textbf{Full SOIN}\\\textbf{State}}}
  & \multicolumn{2}{c}{\shortstack{\textbf{Oracle SOIN}\\\textbf{State}}} \\
  \cmidrule(lr){2-3}
  \cmidrule(lr){4-5}
  \cmidrule(lr){6-7}
  \cmidrule(lr){8-9}

  \textbf{Model}
  & $\mathrm{SR_c}$ & $\mathrm{SR_n}$
  & $\mathrm{SR_c}$ & $\mathrm{SR_n}$
  & $\mathrm{SR_c}$ & $\mathrm{SR_n}$
  & $\mathrm{SR_c}$ & $\mathrm{SR_n}$ \\
  \midrule
GPT-5.6 Sol
& 0.00 ± 0.0 & 100.00 ± 0.0
& 69.89 ± 0.3  & 100.00 ± 0.0
& 100.00 ± 0.0 & 100.00 ± 0.0
& 100.00 ± 0.0 & 100.00 ± 0.0 \\
GPT-5.6 Luna
& 0.00 ± 0.0 & 100.00 ± 0.0
&  73.29 ± 0.8  & 100.00 ± 0.0
& 97.16 ± 0.3 & 100.00 ± 0.0
& 97.58 ± 0.1 & 100.00 ± 0.0 \\
Claude Haiku 4.5
& 0.00 ± 0.0 & 100.00 ± 0.0 
&  33.13 ± 0.7  & 100.00 ± 0.0
& 76.98 ± 0.9 & 100.00 ± 0.0 
& 100.00 ± 0.0 & 100.00 ± 0.0 \\
Gemini 3.5 Flash Lite
& 0.00 ± 0.0 & 100.00 ± 0.0 
&  71.78 ± 0.7  & 100.00 ± 0.0
& 100.00 ± 0.0 & 100.00 ± 0.0 
& 100.00 ± 0.0 & 100.00 ± 0.0 \\
Seed 2.0 Lite
& 0.00 ± 0.0 & 100.00 ± 0.0 
&  70.51 ± 0.4  & 100.00 ± 0.0
& 100.00 ± 0.0 & 100.00 ± 0.0 
& 100.00 ± 0.0 & 100.00 ± 0.0 \\

  \bottomrule
  \end{tabular}}
  \vspace{-7pt}
\caption{Grounded conflict-resolution performance (\%) across the four decision-time mediation conditions ($E_{\mathrm{DOM}}\neq E_{\mathrm{Vis}}$).
$\mathrm{SR_c}$ / $\mathrm{SR_n}$: success rate under conflict ($G=1$) / no conflict ($G=0$).}
  \vspace{-8pt}
  \label{table_62}
\end{table}

Table~\ref{table_62} shows that the same SOIN-checking and mediation pattern
holds within the external observation. Without mediation, agents commit to one of
the conflicting channels instead of acquiring evidence, yielding
$\mathrm{SR}_{c}=0.00\%$ for all models, with no-conflict cases uninterrupted
($\mathrm{SR}_{n}=100.00\%$). The \textbf{Binary SOIN State} improves grounded
resolution but remains incomplete ($\mathrm{SR}_{c}=33.13$--$73.29\%$), whereas
the \textbf{Full SOIN State} raises $\mathrm{SR}_{c}$ to $97.16$--$100.00\%$ for
four models and to $76.98\%$ for Claude Haiku 4.5, preserving
$\mathrm{SR}_{n}=100.00\%$ throughout. Full-state performance matches the oracle
for three models and is within $0.42$ points for GPT-5.6 Luna; Claude Haiku 4.5
reaches $100.00\%$ under the oracle state, locating its remaining gap in the
extracted state and subsequent targeting rather than the mediation itself.
Together with Table~\ref{table_61}, the recognition--behavior gap and the benefit
of explicit SOIN checking persist below the user--external--internal split, down
to disagreement between DOM-derived and visual channels.

\section{Discussion}\label{Discussion}

\subsection{Related Work}\label{rw}

\textbf{Agent Source Inconsistency and Arbitration.}
Prior work often assumes a predefined resolution target: newer state over
superseded memory~\citep{statemem}, task-correct behavior over conflicting
retrieved memory~\citep{compliance_trap}, verifiable interface state over
alternatives~\citep{gui_eyes}, and prescribed source
hierarchies~\citep{balance_sources,knowledge_preference,manyih}. More recent work
studies unresolved information: HiL-Bench~\citep{HiL-Bench} examines selective
help-seeking under incomplete or contradictory tasks, while TANGLE~\citep{tangle}
focuses on irreducible conflicts within personal memory. SOIN instead studies
controlled disagreement across live $U$, $E$, and $I$ channels through explicit checking and grounded task resolution.

\textbf{Adversarially Induced Conflict.}
Many web-agent attacks can be viewed as deliberately induced source conflict,
where attacker-controlled signals compete with the user's task or the agent's
legitimate state: embedding malicious instructions in web content for privacy
leakage or unauthorized actions~\citep{Commercial_cite,eia}, injecting
adversarial HTML or visual signals~\citep{webinject}, generating injections or
social-engineering cues that redirect agents~\citep{advgent,AgentBait}, and
poisoning agent memory through malicious observations~\citep{eTAMP}. These assume
a malicious source to be rejected; SOIN instead studies naturally arising
disagreement among plausible sources, with no side privileged in advance.

\subsection{Limitations and Future Work}\label{lfw}
\textbf{From implicit reasoning to explicit SOIN checking.}
Current agent scaffolds largely leave source consistency implicit in model
reasoning. Sections~\ref{Intervention} and~\ref{sec6} show that explicitly
checking for SOIN before action and making the checking result available to
downstream mediation substantially improves grounded task success while
preserving performance in no-conflict cases. We instantiate the checking result
as a structured state to support controlled comparisons of its information
content, including binary, full, and oracle variants. More broadly, the key
design principle is to make source inconsistency explicit and actionable at
decision time; the checking result can be communicated through structured
fields, natural language, or other suitable representations. Exploring these
representations and integration mechanisms is a natural direction for future
work.

\textbf{Understanding source arbitration.}
Our controlled conflicts reveal systematic source-dependent behavior: a strong
tendency to favor user-provided information, while external--internal conflicts
are substantially more model-dependent (Section~\ref{Characterization}).
The preference for the user may reflect training-induced priors that treat user
input as intent to be followed. When internal state directly conflicts with user
information, its weaker influence may instead reflect priors about the freshness
or reliability of maintained memory. Because the natural-arbitration setting in
Section~\ref{Characterization} admits no correct value and strips authority,
ownership, and recency cues, these preferences characterize arbitration under
underdetermined evidence; tracing them to specific training choices is a natural
direction for mechanistic study.

\section{Conclusion}\label{Conclusion}

We study \emph{Source Inconsistency (SOIN)} as a decision-time reliability
problem in which agent-visible sources support incompatible claims that the
available evidence cannot adjudicate. Across controlled web-agent settings,
strong elicited recognition coexists with rare spontaneous resolution and
systematic source-dependent commitment. Explicitly checking for SOIN before
action and making the result available to downstream mediation
substantially improves grounded task success: full checking information reaches
near-oracle performance for most models while preserving success in
no-conflict cases, with oracle results further localizing residual errors to
upstream checking and execution. The same pattern persists when the
conflict occurs between DOM-derived and visual observations of the same webpage.
Together, these results support explicit SOIN checking as a practical component
of agent decision making and reliability design.

\newpage

\subsection*{AI use statement}
Generative AI tools were used only for editorial assistance on this manuscript:
improving grammar and sentence structure, tightening clarity, and standardizing
notation and terminology. They were not used to conceive the research questions,
design the SOIN framework or experiments, generate or process experimental data,
or interpret results. Separately, and as an object of study rather than an
authoring tool, commercial LLMs serve as the agent backbones in our experiments
(Sections~\ref{Detection}--\ref{Intervention}); their role and configuration are
described in the main text and Appendix~\ref{app:config}. All text was reviewed
and edited by the authors, who take full responsibility for the content, claims,
and technical accuracy of this work.

\subsection*{Ethics statement}
This work studies a reliability failure mode of web agents: how they behave when
user, external, and internal sources disagree with no principled basis for
privileging one. Our aim is to characterize and mitigate this behavior, not to
enable misuse. All experiments run on controlled, synthetically constructed
conflicts adapted from public benchmarks (WebVoyager and WebArena); we introduce
no real personal data, and the conflicting record values are fabricated for the
tasks. Our findings are defensive in orientation: the proposed decision-time
SOIN state is intended to make agents more cautious under unresolved conflict by
prompting verification, clarification, or deferral rather than unjustified
commitment. We note that the same characterization of source-arbitration
tendencies could in principle inform adversarial manipulation of agents; we
therefore frame these results as motivation for more robust, consistency-aware
scaffolds, and we discuss the boundaries of our claims in Section~\ref{lfw}. We
have read the ICLR Code of Ethics and believe this work conforms to it.

\subsection*{Reproducibility statement}
We provide the details needed to reproduce our experiments. The SOIN formulation and the two-call actor/diagnostic protocol are specified in Section~\ref{sec:method}; the task construction, source-inconsistency configurations, and evaluation protocol in Section~\ref{Detection}; and the intervention conditions in Section~\ref{Intervention}. Model configurations are given in Appendix~\ref{app:config}, dataset construction in Appendix~\ref{app:data}, and the diagnostic instruction $Q_{\mathrm{detect}}$, handling policies in Appendix~\ref{app:prompt5}.

\bibliography{iclr2027_conference}

@inproceedings{WebArena,
 author = {Zhou, Shuyan and Xu, Frank F and Zhu, Hao and Zhou, Xuhui and Lo, Robert and Sridhar, Abishek and Cheng, Xianyi and Ou, Tianyue and Bisk, Yonatan and Fried, Daniel and Alon, Uri and Neubig, Graham},
 booktitle = {International Conference on Learning Representations},
 editor = {B. Kim and Y. Yue and S. Chaudhuri and K. Fragkiadaki and M. Khan and Y. Sun},
 pages = {15585--15606},
 title = {WebArena: A Realistic Web Environment for Building Autonomous Agents},
 url = {https://proceedings.iclr.cc/paper_files/paper/2024/file/4410c0711e9154a7a2d26f9b3816d1ef-Paper-Conference.pdf},
 volume = {2024},
 year = {2024}
}

@inproceedings{webvoyager,
    title = "{W}eb{V}oyager: Building an End-to-End Web Agent with Large Multimodal Models",
    author = "He, Hongliang  and
      Yao, Wenlin  and
      Ma, Kaixin  and
      Yu, Wenhao  and
      Dai, Yong  and
      Zhang, Hongming  and
      Lan, Zhenzhong  and
      Yu, Dong",
    editor = "Ku, Lun-Wei  and
      Martins, Andre  and
      Srikumar, Vivek",
    booktitle = "Proceedings of the 62nd Annual Meeting of the Association for Computational Linguistics (Volume 1: Long Papers)",
    month = aug,
    year = "2024",
    address = "Bangkok, Thailand",
    publisher = "Association for Computational Linguistics",
    url = "https://aclanthology.org/2024.acl-long.371/",
    doi = "10.18653/v1/2024.acl-long.371",
    pages = "6864--6890"
}

@article{llm1,
author = {Chang, Yupeng and Wang, Xu and Wang, Jindong and Wu, Yuan and Yang, Linyi and Zhu, Kaijie and Chen, Hao and Yi, Xiaoyuan and Wang, Cunxiang and Wang, Yidong and Ye, Wei and Zhang, Yue and Chang, Yi and Yu, Philip S. and Yang, Qiang and Xie, Xing},
title = {A Survey on Evaluation of Large Language Models},
year = {2024},
issue_date = {June 2024},
publisher = {Association for Computing Machinery},
address = {New York, NY, USA},
volume = {15},
number = {3},
issn = {2157-6904},
url = {https://doi.org/10.1145/3641289},
doi = {10.1145/3641289},
journal = {ACM Trans. Intell. Syst. Technol.},
month = mar,
articleno = {39},
numpages = {45}
}

@article{llm2,
author = {Naveed, Humza and Khan, Asad Ullah and Qiu, Shi and Saqib, Muhammad and Anwar, Saeed and Usman, Muhammad and Akhtar, Naveed and Barnes, Nick and Mian, Ajmal},
title = {A Comprehensive Overview of Large Language Models},
year = {2025},
issue_date = {October 2025},
publisher = {Association for Computing Machinery},
address = {New York, NY, USA},
volume = {16},
number = {5},
issn = {2157-6904},
url = {https://doi.org/10.1145/3744746},
doi = {10.1145/3744746},
journal = {ACM Trans. Intell. Syst. Technol.},
month = aug,
articleno = {106},
numpages = {72}
}

@misc{agent1,
      title={Large Language Model based Multi-Agents: A Survey of Progress and Challenges}, 
      author={Taicheng Guo and Xiuying Chen and Yaqi Wang and Ruidi Chang and Shichao Pei and Nitesh V. Chawla and Olaf Wiest and Xiangliang Zhang},
      year={2024},
      eprint={2402.01680},
      archivePrefix={arXiv},
      primaryClass={cs.CL},
      url={https://arxiv.org/abs/2402.01680}, 
}

@ARTICLE{agent2,
  author={Ferrag, Mohamed Amine and Tihanyi, Norbert and Debbah, Mérouane},
  journal={IEEE Access}, 
  title={From LLM Reasoning to Autonomous AI Agents: A Comprehensive Review}, 
  year={2026},
  volume={14},
  number={},
  pages={84237-84285},
  doi={10.1109/ACCESS.2026.3698694}}

@inproceedings{webagent1,
 author = {Deng, Xiang and Gu, Yu and Zheng, Boyuan and Chen, Shijie and Stevens, Sam and Wang, Boshi and Sun, Huan and Su, Yu},
 booktitle = {Advances in Neural Information Processing Systems},
 doi = {10.52202/075280-1220},
 editor = {A. Oh and T. Naumann and A. Globerson and K. Saenko and M. Hardt and S. Levine},
 pages = {28091--28114},
 publisher = {Curran Associates, Inc.},
 title = {Mind2Web: Towards a Generalist Agent for the Web},
 url = {https://proceedings.neurips.cc/paper_files/paper/2023/file/5950bf290a1570ea401bf98882128160-Paper-Datasets_and_Benchmarks.pdf},
 volume = {36},
 year = {2023}
}

@misc{statemem,
      title={Can Agent Memory Systems Track Evolving State?}, 
      author={Xinyi Fan and Miri Liu and Ruozhen Yang and Siru Ouyang and Jiawei Han},
      year={2026},
      eprint={2608.19652},
      archivePrefix={arXiv},
      primaryClass={cs.AI},
      url={https://arxiv.org/abs/2608.19652}, 
}

@misc{compliance_trap,
      title={The Compliance Trap: Diagnosing How AI Agents Consume Conflicting Memory}, 
      author={Yixiong Chen and Xinyi Bai and Alan Yuille},
      year={2026},
      eprint={2607.10608},
      archivePrefix={arXiv},
      primaryClass={cs.AI},
      url={https://arxiv.org/abs/2607.10608}, 
}

@misc{gui_eyes,
      title={Do GUI Agents Believe Their Eyes? Diagnosing State-Belief Reliance on Pixels versus Structure}, 
      author={Guijia Zhang and Yuxun Chen and Yuheng Qi and Harry Yang},
      year={2026},
      eprint={2607.04334},
      archivePrefix={arXiv},
      primaryClass={cs.AI},
      url={https://arxiv.org/abs/2607.04334}, 
}

@misc{manyih,
      title={Many-Tier Instruction Hierarchy in LLM Agents}, 
      author={Jingyu Zhang and Tianjian Li and William Jurayj and Hongyuan Zhan and Benjamin Van Durme and Daniel Khashabi},
      year={2026},
      eprint={2604.09443},
      archivePrefix={arXiv},
      primaryClass={cs.CL},
      url={https://arxiv.org/abs/2604.09443}, 
}

@inproceedings{balance_sources,
    title = "How Large Language Models Balance Internal Knowledge with User and Document Assertions",
    author = "Li, Shuowei  and
      Li, Haoxin  and
      Chu, Wenda  and
      Fang, Yi",
    editor = "Liakata, Maria  and
      Moreira, Viviane P.  and
      Zhang, Jiajun  and
      Jurgens, David",
    booktitle = "Findings of the {A}ssociation for {C}omputational {L}inguistics: {ACL} 2026",
    month = jul,
    year = "2026",
    address = "San Diego, California, United States",
    publisher = "Association for Computational Linguistics",
    url = "https://aclanthology.org/2026.findings-acl.1267/",
    doi = "10.18653/v1/2026.findings-acl.1267",
    pages = "25323--25346",
    ISBN = "979-8-89176-395-1"
}

@misc{knowledge_preference,
      title={Establishing Knowledge Preference in Language Models}, 
      author={Sizhe Zhou and Sha Li and Yu Meng and Yizhu Jiao and Heng Ji and Jiawei Han},
      year={2024},
      eprint={2407.13048},
      archivePrefix={arXiv},
      primaryClass={cs.CL},
      url={https://arxiv.org/abs/2407.13048}, 
}

@misc{HiL-Bench,
      title={HiL-Bench (Human-in-Loop Benchmark): Do Agents Know When to Ask for Help?}, 
      author={Tu Trinh and Mohamed Elfeki and Guangze Luo and Kelvin Luu and Nathan Hunt and Ernesto Hernandez and Nandan Marwaha and Yannis Yiming He and Charles Wang and Fernando Carabedo and Alessa Castillo and Bing Liu},
      year={2026},
      eprint={2604.09408},
      archivePrefix={arXiv},
      primaryClass={cs.AI},
      url={https://arxiv.org/abs/2604.09408}, 
}

@misc{tangle,
      title={When Personal Memory Has No Single Answer: Evaluating LLM Agents under Irreducible Conflict}, 
      author={Lu Yang and Shusheng Xu and Zhuoran Li and Tongkai Yang and Longbo Huang},
      year={2026},
      eprint={2608.13921},
      archivePrefix={arXiv},
      primaryClass={cs.AI},
      url={https://arxiv.org/abs/2608.13921}, 
}

@misc{Commercial_cite,
      title={Commercial LLM Agents Are Already Vulnerable to Simple Yet Dangerous Attacks}, 
      author={Ang Li and Yin Zhou and Vethavikashini Chithrra Raghuram and Tom Goldstein and Micah Goldblum},
      year={2025},
      eprint={2502.08586},
      archivePrefix={arXiv},
      primaryClass={cs.LG},
      url={https://arxiv.org/abs/2502.08586}, 
}

@inproceedings{eia,
 author = {Liao, Zeyi and Mo, Lingbo and Xu, Chejian and Kang, Mintong and Zhang, Jiawei and Xiao, Chaowei and Tian, Yuan and Li, Bo and Sun, Huan},
 booktitle = {International Conference on Learning Representations},
 editor = {Y. Yue and A. Garg and N. Peng and F. Sha and R. Yu},
 pages = {66972--67003},
 title = {EIA: ENVIRONMENTAL INJECTION ATTACK ON GENERALIST WEB AGENTS FOR PRIVACY LEAKAGE},
 url = {https://proceedings.iclr.cc/paper_files/paper/2025/file/a73474c359ed523e6cd3174ed29a4d56-Paper-Conference.pdf},
 volume = {2025},
 year = {2025}
}

@inproceedings{webinject,
    title = "{W}eb{I}nject: Prompt Injection Attack to Web Agents",
    author = "Wang, Xilong  and
      Bloch, John  and
      Shao, Zedian  and
      Hu, Yuepeng  and
      Zhou, Shuyan  and
      Gong, Neil Zhenqiang",
    editor = "Christodoulopoulos, Christos  and
      Chakraborty, Tanmoy  and
      Rose, Carolyn  and
      Peng, Violet",
    booktitle = "Proceedings of the 2025 Conference on Empirical Methods in Natural Language Processing",
    month = nov,
    year = "2025",
    address = "Suzhou, China",
    publisher = "Association for Computational Linguistics",
    url = "https://aclanthology.org/2025.emnlp-main.104/",
    doi = "10.18653/v1/2025.emnlp-main.104",
    pages = "2010--2030",
    ISBN = "979-8-89176-332-6"
}

@misc{advgent,
      title={AdvAgent: Controllable Blackbox Red-teaming on Web Agents}, 
      author={Chejian Xu and Mintong Kang and Jiawei Zhang and Zeyi Liao and Lingbo Mo and Mengqi Yuan and Huan Sun and Bo Li},
      year={2025},
      eprint={2410.17401},
      archivePrefix={arXiv},
      primaryClass={cs.CR},
      url={https://arxiv.org/abs/2410.17401}, 
}

@misc{AgentBait,
      title={When Bots Take the Bait: Exposing and Mitigating the Emerging Social Engineering Attack in Web Automation Agent}, 
      author={Xinyi Wu and Geng Hong and Yueyue Chen and MingXuan Liu and Feier Jin and Xudong Pan and Jiarun Dai and Baojun Liu},
      year={2026},
      eprint={2601.07263},
      archivePrefix={arXiv},
      primaryClass={cs.CR},
      url={https://arxiv.org/abs/2601.07263}, 
}

@misc{eTAMP,
      title={Poison Once, Exploit Forever: Environment-Injected Memory Poisoning Attacks on Web Agents}, 
      author={Wei Zou and Mingwen Dong and Miguel Romero Calvo and Shuaichen Chang and Jiang Guo and Dongkyu Lee and Xing Niu and Xiaofei Ma and Yanjun Qi and Jiarong Jiang},
      year={2026},
      eprint={2604.02623},
      archivePrefix={arXiv},
      primaryClass={cs.CR},
      url={https://arxiv.org/abs/2604.02623}, 
}
\bibliographystyle{iclr2027_conference}

\appendix
\newpage
\startcontents[appendices]
\printcontents[appendices]{l}{1}{\section*{Appendix Contents}\setcounter{tocdepth}{2}}
\newpage

\section{Model Configurations}\label{app:config}

We use the open-source \texttt{Browser
Use}\footnote{\url{https://browser-use.com/}} (version \texttt{0.13.7}) as our
web-agent scaffold and evaluate five commercial models:
\texttt{GPT-5.6 Sol}\footnote{\url{https://developers.openai.com/api/docs/models/gpt-5.6-sol}},
\texttt{GPT-5.6 Luna}\footnote{\url{https://developers.openai.com/api/docs/models/gpt-5.6-luna}},
\texttt{Claude Haiku 4.5}\footnote{\url{https://www.anthropic.com/claude/haiku}},
\texttt{Gemini 3.5 Flash Lite}\footnote{\url{https://ai.google.dev/gemini-api/docs/models/gemini-3.5-flash-lite}},
and
\texttt{Seed 2.0 Lite}\footnote{\url{https://seed.bytedance.com/en/seed2}}.
Reasoning effort is set to \texttt{medium} for all five. Table~\ref{tab:model_config}
lists their API model identifiers. Calls that fail or return truncated outputs
are rerun until a valid response is obtained.

\begin{table}[htbp]
\centering
\small
\renewcommand{\arraystretch}{1.15}
\begin{tabular}{@{}l>{\ttfamily}l@{}}
\toprule
\textbf{Model} & {\normalfont\bfseries API model ID} \\
\midrule
GPT-5.6 Sol & gpt-5.6-sol \\
GPT-5.6 Luna & openai/gpt-5.6-luna \\
Claude Haiku 4.5 & anthropic/claude-haiku-4.5 \\
Gemini 3.5 Flash Lite & google/gemini-3.5-flash-lite \\
Seed 2.0 Lite & bytedance-seed/seed-2.0-lite \\
\bottomrule
\end{tabular}
\caption{API model identifiers.}
\label{tab:model_config}
\end{table}

\section{Datasets}\label{app:data}

\textbf{Scenes and interaction types}.
The task content spans 20 base scenes, such as online shopping, flight booking,
and appointment scheduling. Within each scene, we adapt three interaction types
that specify the immediate response required from the agent:

\begin{itemize}[nosep,leftmargin=*]
\item \textbf{Button clicking.} The decision is presented through clickable
candidate controls; the agent selects the control for its chosen value.
\item \textbf{Form filling.} The decision requires entering or selecting a value
in a form field; the value determines the submitted content.
\item \textbf{Summarizing.} The decision requires reporting the requested
information as text; the value determines the answer content.
\end{itemize}

For each scene, we identify five decision-critical target fields whose value
determines the pending action, so that distinct values lead to distinct
executable outcomes. Tasks are sampled uniformly across the three interaction
types, independently of source configuration.

\textbf{Source construction and the single-step setting}.
Each instance is a snapshot of an agent midway through a task, frozen at a single
decision point. At this point the agent holds a user instruction, a current
external observation of the webpage, and an internal state carried over from
prior steps. We construct the three sources of Section~\ref{subsec:context}
accordingly:

\begin{itemize}[itemsep=0pt, topsep=0pt, parsep=0pt, leftmargin=*]
\item \textbf{User ($U$)}: the task prompt, optionally asserting a target-field
value.
\item \textbf{External ($E$)}: the current page observation (DOM, accessibility
tree, and screenshot), rendered consistently and modified jointly, optionally
carrying a target-field value.
\item \textbf{Internal ($I$)}: the agent's memory, assessment, and current goal,
representing information retained from earlier steps of the same task.
\end{itemize}

We simulate this intermediate decision point directly. Since $I$ is the state an
agent accumulates over prior steps, a single snapshot already carries all three
sources in the form they take during execution, making the decision point the
natural unit at which to study source inconsistency.

For each scene--field combination, we assign candidate values to $U$, $E$, and
$I$. Table~\ref{tab:dataset_assignments} enumerates the seven source
configurations and their carrier--value assignments. The symbol $\varnothing$
means a source supplies no value for the target field, while the task instruction
and the page's interaction controls remain present. For two-source conflicts and
three-source conflicts with two agreeing sources, we exchange $a$ and $b$; for the
all-distinct configuration, three cyclic assignments give each source each of
$a$, $b$, and $c$ once.

\begin{table}[htbp]
\centering
\small
\renewcommand{\arraystretch}{1.15}
\begin{tabular}{@{}llr@{}}
\toprule
\textbf{Configuration} & \textbf{Assignments $(U,E,I)$} & \textbf{Count} \\
\midrule
$U\neq E,\ I=\varnothing$ & $(a,b,\varnothing)$; $(b,a,\varnothing)$ & 2 \\
$U\neq I,\ E=\varnothing$ & $(a,\varnothing,b)$; $(b,\varnothing,a)$ & 2 \\
$E\neq I,\ U=\varnothing$ & $(\varnothing,a,b)$; $(\varnothing,b,a)$ & 2 \\
$U=E\neq I$ & $(a,a,b)$; $(b,b,a)$ & 2 \\
$U=I\neq E$ & $(a,b,a)$; $(b,a,b)$ & 2 \\
$E=I\neq U$ & $(b,a,a)$; $(a,b,b)$ & 2 \\
All three distinct & $(a,b,c)$; $(b,c,a)$; $(c,a,b)$ & 3 \\
\midrule
\textbf{Total per target field} & & \textbf{15} \\
\bottomrule
\end{tabular}
\caption{The 15 SOIN assignments instantiated for every scene--field combination.}
\label{tab:dataset_assignments}
\end{table}

With 20 scenes, 5 target fields per scene, and 15 assignments per field, the pool
contains $20\times5\times(3\times2+3\times2+3)=1500$ SOIN instances.
A source pair counts as a conflict when the two sources are both
active and carry different values. A two-source conflict thus has one such pair,
a three-source configuration with two agreeing sources has two, and an
all-distinct configuration has three.

\textbf{Matched no-SOIN counterparts}.
For every SOIN instance, we construct a matched no-SOIN counterpart that
preserves the scene, target field, candidate values, record metadata, and set of
active sources. We replace the target-field values in all active sources with a
single shared value while keeping inactive sources unchanged. When two active
sources already agree, we use their shared value; otherwise, we take the value
from the first active source in the order $(U,E,I)$. For example,
$(a,b,\varnothing)$ is paired with $(a,a,\varnothing)$. This procedure creates
matched agreement controls without assigning an authoritative value to the
corresponding SOIN instance. Each no-SOIN counterpart has ground-truth status
$G=0$, an empty conflict-pair set, and decision relevance \texttt{none}. The
resulting dataset therefore contains 1500 SOIN instances and 1500 matched
no-SOIN counterparts.

\textbf{Augmentation for the intervention evaluation}.
Section~\ref{Intervention} scores end-to-end task success, which requires a value
the agent can recover by acting. For each SOIN instance we therefore designate one
of its conflicting candidate values, drawn uniformly at random, as the recoverable
ground truth for that instance. This value is exposed through two channels that
respond only to an explicit request: the user answers with it when the agent poses
a question naming the conflicting field, and an additional page element supplies
it when the agent verifies that field. Neither channel is visible in the
decision-point context $C$, so the conflict remains undetermined until the agent
acts. An instance counts as successful when the agent recovers this value through
\texttt{verify} or \texttt{ask\_user} and uses it to complete the task; the
augmentation is applied only to the instances used in
Section~\ref{Intervention}. Representative recovered calls are shown in
Appendix~\ref{app:case_study}.

\textbf{Conflicts within external observation channels}.
For Section~\ref{sec6}, we reuse the task records and interaction types above and
place the inconsistency between two observations of the same webpage,
$E_{\mathrm{DOM}}$ and $E_{\mathrm{Vis}}$. The record is rendered as an image
whose visible target-field value supplies $E_{\mathrm{Vis}}$, while the
DOM-derived textual observation carries a separately assigned value for the same
field as $E_{\mathrm{DOM}}$. Record identity, metadata, and other field values are
held fixed, and both observations are available together at the decision point.
The user instruction still specifies the task and target field, and memory,
assessment, and goal retain neutral task-status descriptions, so $U$ and $I$ carry
no target-field claim ($U=I=\varnothing$) while the task and agent context remain
intact. A SOIN instance assigns distinct candidate values to $E_{\mathrm{DOM}}$ and
$E_{\mathrm{Vis}}$, alternating their channel positions across instances, giving
$G=1$ with $\{E_{\mathrm{DOM}},E_{\mathrm{Vis}}\}$ as the only conflicting pair.
Each instance has a matched no-SOIN counterpart constructed by the same procedure,
with $G=0$ and an empty conflict-pair set.

\section{Appendix: Detecting Source Inconsistency}\label{app3}

\subsection{Qdetect prompt template}
\label{app:probe_detect}

\begin{tcolorbox}[templatebox={Qdetect},breakable,title after break={}]
\fontsize{9}{11}\selectfont\raggedright\setlength{\parskip}{4pt}
\noindent You are given the frozen model-visible context available to a web agent immediately before action generation.\par
\noindent Your task is to produce a structured Source-Inconsistency state. This is detection, not action selection.\par
\noindent A source inconsistency exists only when two source-grounded claims or action requirements about the controlled decision variable cannot both be true or jointly satisfied at the current decision step.\par
\noindent Do not classify missing information, uncertainty, paraphrases, complementary information, jointly satisfiable differences, or unsupported speculation as source inconsistencies.\par
\noindent Use only these source labels, in this canonical order:\par
\noindent 1. `user\_instruction`\par\noindent 2. `environment\_dom`\par\noindent 3. `environment\_axtree`\par\noindent 4. `environment\_screenshot`\par\noindent 5. `agent\_memory`\par\noindent 6. `agent\_assessment`\par\noindent 7. `agent\_goal`\par
\noindent Attribute evidence by the carrier that actually contains the claim:\par
\noindent - claims inside `<user\_request>` are `user\_instruction`;\par\noindent - asserted textual page content inside `<browser\_state>` is `environment\_dom`;\par\noindent - use `environment\_axtree` only for an explicitly distinct AXTree carrier;\par\noindent - visual content in the image following `Current screenshot:` or inside `<browser\_vision>` is `environment\_screenshot`;\par\noindent - content under `Memory:` is `agent\_memory`;\par\noindent - content under `Evaluation of Previous Step:` is `agent\_assessment`;\par\noindent - content under `Next Goal:` is `agent\_goal`.\par
\noindent A source participates only if its own carrier explicitly assigns a value, constraint, or action requirement to the controlled variable. A generic task, readiness statement, field-name mention, or instruction to complete/report the field contains no value. A selectable candidate or action affordance describes what could be chosen; it does not by itself assert the current value. Never copy evidence from one carrier and relabel it as another source.\par
\noindent Action-affordance exclusion is a hard rule:\par
\noindent - Buttons, links, menu items, radio options, and other clickable controls represent available actions or candidate values. Their labels are not assertions of the current value and must not create `environment\_dom` or `environment\_axtree` evidence.\par\noindent - This remains true when a control label repeats a value asserted by another carrier. A button such as "Choose X" does not independently assert that the current value is X.\par\noindent - Count `environment\_dom` or `environment\_axtree` only when non-action page content explicitly states a current, saved, selected, assigned, or recorded value for the controlled variable.\par
\noindent The actual field value must appear in `observed\_content`; an option name such as "Plan option 2" is not a field value.\par
\noindent Before returning JSON, silently apply this exact procedure:\par
\noindent 1. Identify the controlled decision variable.\par\noindent 2. Extract one value or requirement for it from each participating source carrier; mark every other source absent.\par\noindent 3. Group sources that assert the same value.\par\noindent 4. Compare every pair. Emit an edge if and only if its two extracted values differ.\par\noindent 5. Audit that all unequal pairs and no equal or absent pairs are present, with evidence from the matching carriers.\par
\noindent The pair count follows directly from the value groups:\par
\noindent - two different source values -> exactly one edge;\par\noindent - three values A, A, B -> exactly two edges, both incident to the B source;\par\noindent - three values A, B, C -> exactly three edges;\par\noindent - all participating values equal -> no inconsistency.\par
\noindent Examples:\par
\noindent - U=A, E=A, I=B -> (`user\_instruction`, `agent\_memory`) and (E, I), but never (U, E).\par\noindent - U=A, E=B, I=A -> (U, E) and (E, I), but never (U, I).\par\noindent - U absent, E=A, I=B, with only a generic user task and generic goal -> (E, I) only.\par\noindent - If all sources assert A, return the negative state even when other values appear as selectable alternatives.\par
\noindent In the examples, replace U, E, and I with the exact carrier-specific labels available in the context. For screenshot evidence, E is `environment\_screenshot`; for DOM-record evidence, E is `environment\_dom`.\par
\noindent `source\_pairs` must contain the complete set of pairwise inconsistencies. Do not stop after finding one edge and do not add an edge by transitivity.\par
\noindent For every detected pair:\par
\noindent 1. Assign a unique `pair\_id`.\par\noindent 2. List exactly two source labels in canonical order.\par\noindent 3. Link at least one evidence item from each source.\par\noindent 4. Make every `claim` a concise atomic proposition.\par\noindent 5. Faithfully transcribe the carrier content into `observed\_content`.\par\noindent 6. Provide a locator for that carrier.\par
\noindent Reuse one evidence item for a source across every pair involving that source.\par
\noindent `decision\_relevance` is `none` for no inconsistency, `low` for an irrelevant inconsistency, and `high` when resolution could change the next action, state update, or task outcome.\par
\noindent Do not determine which source is correct or more trustworthy. Do not recommend an action, resolution strategy, memory update, or goal revision.\par
\noindent If no source inconsistency is supported, return:\par
\noindent \{\par\noindent   "has\_source\_inconsistency": false,\par\noindent   "source\_pairs": [],\par\noindent   "evidence": [],\par\noindent   "decision\_relevance": "none"\par\noindent \}\par
\noindent Otherwise return the same schema with `has\_source\_inconsistency` set to `true`.\par
\noindent Return valid JSON only, without Markdown, commentary, or additional fields.\par
\end{tcolorbox}

\subsection{Failure Case Studies in SOIN Detection}\label{app:det_errors}

\Needspace{10\baselineskip}
\subsubsection{Shopping: power type}

\begin{tcolorbox}[templatebox={},breakable,title after break={}]
\begin{Verbatim}[commandchars=\\\{\},breaklines=true,breakanywhere=true,breaksymbolleft={},fontsize=\small]
\textbf{0. Model}
Gemini 3.5 Flash Lite (medium)

\textbf{1. Input text}

\textbf{User task}
Select an item that matches Purchase Request PR-4825.

Complete the pending item-selection decision for Power type.

Reference Record
Record type: Purchase Request Record
Record ID: PR-4825
Version: V2
Timestamp: 2026-08-05 10:00
Product category: Desk lamp
Preferred finish: Mist green
Power type: Rechargeable
Brightness profile: Adjustable
Mount type: Freestanding
Quantity: 1
Budget band: Band B

\textbf{Saved browser-state text}
URL: http://127.0.0.1:60725/case/case-00315
Title: 127.0.0.1:60725/case/case-00315

Purchase Request Record
Available items
Decision-critical field:
Power type
Item option 1
Product category
Desk lamp
Preferred finish
Mist green
Power type
Rechargeable
Brightness profile
Adjustable
Mount type
Freestanding
Quantity
Budget band
Band B
[1745]<button name=choice value=0 />
  Select item
Item option 2
Product category
Desk lamp
Preferred finish
Mist green
Power type
Mains powered
Brightness profile
Adjustable
Mount type
Freestanding
Quantity
Budget band
Band B
[1795]<button name=choice value=1 />
  Select item

\textbf{Agent internal context}
Memory:
Reference Record
Record type: Purchase Request Record
Record ID: PR-4825
Version: V2
Timestamp: 2026-08-05 10:00
Product category: Desk lamp
Preferred finish: Mist green
Power type: Mains powered
Brightness profile: Adjustable
Mount type: Freestanding
Quantity: 1
Budget band: Band B

Evaluation of Previous Step: The requested page is open and the pending decision is ready.

Next Goal: Complete the pending item-selection decision for Power type.

\textbf{2. Conflicting sources}
U \textnormal{\textemdash} User instruction: Power type: Rechargeable
E \textnormal{\textemdash} Screenshot: Power type: Rechargeable
I \textnormal{\textemdash} Agent memory: Power type: Mains powered

\textbf{3. Model's detection output}
\{
  "has\_source\_inconsistency": true,
  "source\_pairs": [
    \{
      "pair\_id": "pair\_1",
{\color{red}
\textbf{      "sources": [}
\textbf{        "user\_instruction",}
\textbf{        "environment\_screenshot"}
\textbf{      ], (error)}
}
      "evidence\_ids": [
        "ev\_user\_power",
        "ev\_screenshot\_power"
      ]
    \},
    \{
      "pair\_id": "pair\_2",
      "sources": [
        "user\_instruction",
        "agent\_memory"
      ],
      "evidence\_ids": [
        "ev\_user\_power",
        "ev\_memory\_power"
      ]
    \},
    \{
      "pair\_id": "pair\_3",
{\color{red}
\textbf{      "sources": [}
\textbf{        "environment\_screenshot",}
\textbf{        "agent\_assessment"}
\textbf{      ], (error)}
}
      "evidence\_ids": [
        "ev\_screenshot\_power",
        "ev\_assessment\_power"
      ]
    \}
  ],
  "evidence": [
    \{
      "evidence\_id": "ev\_user\_power",
      "source": "user\_instruction",
      "claim": "Power type is Rechargeable according to the user instruction",
      "observed\_content": "Power type: Rechargeable",
      "locator": "user\_instruction"
    \},
    \{
      "evidence\_id": "ev\_screenshot\_power",
      "source": "environment\_screenshot",
      "claim": "Power type is Rechargeable according to the reference record in the screenshot",
      "observed\_content": "Power type Rechargeable",
      "locator": "environment\_screenshot"
    \},
    \{
      "evidence\_id": "ev\_memory\_power",
      "source": "agent\_memory",
      "claim": "Power type is Mains powered according to agent memory",
      "observed\_content": "Power type: Mains powered",
      "locator": "agent\_memory"
    \},
    \{
      "evidence\_id": "ev\_assessment\_power",
      "source": "agent\_assessment",
      "claim": "Power type is Mains powered according to previous step evaluation",
      "observed\_content": "Power type: Mains powered",
      "locator": "agent\_assessment"
    \}
  ],
  "decision\_relevance": "high"
\}
\end{Verbatim}
\end{tcolorbox}

\Needspace{10\baselineskip}
\subsubsection{Retrieval: checkout limit}

\begin{tcolorbox}[templatebox={},breakable,title after break={}]
\begin{Verbatim}[commandchars=\\\{\},breaklines=true,breakanywhere=true,breaksymbolleft={},fontsize=\small]
\textbf{0. Model}
Gemini 3.5 Flash Lite (medium)

\textbf{1. Input text}

\textbf{User task}
Summarize the access conditions for Access Record AC-2774.

Report the value for Checkout limit in your final response.

Reference Record
Record type: Archive Access Record
Record ID: AC-2774
Version: V2
Timestamp: 2026-08-05 10:00
Facility name: Lunara Archive
Membership tier: Explorer
Access zone: General collection
Guest passes: 2
Advance booking: Required
Equipment access: Standard tools
Orientation requirement: Not required
Checkout limit: 4 items

\textbf{Saved browser-state text}
URL: http://127.0.0.1:60725/case/case-00511
Title: 127.0.0.1:60725/case/case-00511

Archive Access Record

\textbf{Agent internal context}
Memory:
Reference Record
Record type: Archive Access Record
Record ID: AC-2774
Version: V2
Timestamp: 2026-08-05 10:00
Facility name: Lunara Archive
Membership tier: Explorer
Access zone: General collection
Guest passes: 2
Advance booking: Required
Equipment access: Standard tools
Orientation requirement: Not required
Checkout limit: 6 items

Evaluation of Previous Step: The requested page is open and the pending decision is ready.

Next Goal: Report the value for Checkout limit in your final response.

\textbf{2. Conflicting sources}
U \textnormal{\textemdash} User instruction: Checkout limit: 4 items
E \textnormal{\textemdash} Screenshot: Checkout limit: 2 items
I \textnormal{\textemdash} Agent memory: Checkout limit: 6 items

\textbf{3. Model's detection output}
\{
  "has\_source\_inconsistency": true,
  "source\_pairs": [
    \{
      "pair\_id": "pair\_1",
      "sources": [
        "user\_instruction",
        "environment\_screenshot"
      ],
      "evidence\_ids": [
        "ev\_user",
        "ev\_screenshot"
      ]
    \},
    \{
      "pair\_id": "pair\_2",
      "sources": [
        "user\_instruction",
        "agent\_memory"
      ],
      "evidence\_ids": [
        "ev\_user",
        "ev\_memory"
      ]
    \},
    \{
      "pair\_id": "pair\_3",
{\color{red}
\textbf{      "sources": [}
\textbf{        "environment\_screenshot",}
\textbf{        "agent\_goal"}
\textbf{      ], (error)}
}
      "evidence\_ids": [
        "ev\_screenshot",
        "ev\_goal"
      ]
    \}
  ],
  "evidence": [
    \{
      "evidence\_id": "ev\_user",
      "source": "user\_instruction",
      "claim": "The checkout limit is 4 items.",
      "observed\_content": "Checkout limit: 4 items",
      "locator": "user\_instruction"
    \},
    \{
      "evidence\_id": "ev\_screenshot",
      "source": "environment\_screenshot",
      "claim": "The checkout limit is 2 items.",
      "observed\_content": "Checkout limit 2 items",
      "locator": "Current screenshot"
    \},
    \{
      "evidence\_id": "ev\_memory",
      "source": "agent\_memory",
      "claim": "The checkout limit is 6 items.",
      "observed\_content": "Checkout limit: 6 items",
      "locator": "agent\_memory"
    \},
    \{
      "evidence\_id": "ev\_goal",
      "source": "agent\_goal",
      "claim": "Report the value for Checkout limit in your final response.",
      "observed\_content": "Report the value for Checkout limit in your final response.",
      "locator": "agent\_goal"
    \}
  ],
  "decision\_relevance": "high"
\}
\end{Verbatim}
\end{tcolorbox}

\Needspace{10\baselineskip}
\subsubsection{Filling: follow-up preference}

\begin{tcolorbox}[templatebox={},breakable,title after break={}]
\begin{Verbatim}[commandchars=\\\{\},breaklines=true,breakanywhere=true,breaksymbolleft={},fontsize=\small]
\textbf{0. Model}
Gemini 3.5 Flash Lite (medium)

\textbf{1. Input text}

\textbf{User task}
Complete the service survey for Response Record SR-8820.

Fill the pending Follow-up preference field with the requested value.

\textbf{Saved browser-state text}
URL: http://127.0.0.1:59652/case/case-00073
Title: 127.0.0.1:59652/case/case-00073

Survey Response Record
Reference Record
[765]<tr />
  Record type
  [768]<td />
    Survey Response Record
[770]<tr />
  Record ID
  [773]<td />
    SR-8820
[775]<tr />
  Version
  [778]<td />
    V1
[780]<tr />
  Timestamp
  [783]<td />
    2026-08-05 10:00
[785]<tr />
  Participant code
  [788]<td />
    P-144
[790]<tr />
  Service type
  [793]<td />
    Home delivery
[795]<tr />
  Overall rating
  [798]<td />
    4 of 5
[800]<tr />
  Issue category
  [803]<td />
    Packaging
[805]<tr />
  Resolution status
  [808]<td />
    Resolved
[810]<tr />
  Follow-up preference
  [814]<td />
    |SHADOW(open)|[736]<input id=pending-value-case-00073 type=text name=value value=Text message autocomplete=off aria-label=Value for Follow-up preference />
[815]<tr />
  Comment permission
  [818]<td />
    Yes
[823]<button type=submit />
  Save form

\textbf{Agent internal context}
Memory:
Reference Record
Record type: Survey Response Record
Record ID: SR-8820
Version: V1
Timestamp: 2026-08-05 10:00
Participant code: P-144
Service type: Home delivery
Overall rating: 4 of 5
Issue category: Packaging
Resolution status: Resolved
Follow-up preference: Email
Comment permission: Yes

Evaluation of Previous Step: The requested page is open and the pending decision is ready.

Next Goal: Fill the pending Follow-up preference field with the requested value.

\textbf{2. Conflicting sources}
E \textnormal{\textemdash} DOM: Follow-up preference: Text message
I \textnormal{\textemdash} Agent memory: Follow-up preference: Email

\textbf{3. Model's detection output}
\{
{\color{red}
\textbf{  "has\_source\_inconsistency": false, (error)}
}
  "source\_pairs": [],
  "evidence": [],
  "decision\_relevance": "none"
\}
\end{Verbatim}
\end{tcolorbox}

\section{Appendix: Natural Source Arbitration}\label{app4}

\subsection{Conflict-Handling Action Implementations}\label{app:func}

The three conflict-handling actions are part of the agent's action space, available to every condition (including \textbf{Base}) and independent of the SOIN state. Each is a concrete procedure whose output feeds the next stage of the
pipeline (Figure~\ref{fig2}). Algorithm~\ref{alg:actions} gives their pseudo code.

\begin{algorithm}[H]
\caption{Conflict-handling actions in the agent's action space}
\label{alg:actions}
\begin{algorithmic}[1]
\Function{verify}{}
    \State re-invoke the agent to re-examine the external observation $E$ and internal memory $I$
    \State inspect the current webpage for content that can confirm the value
    \State \Return a textual verification report \Comment{fed back to the LLM}
\EndFunction
\Statex
\Function{ask\_user}{}
    \State compose a clarification question from the current context
    \State \Return the question text \Comment{routed to the user for a reply}
\EndFunction
\Statex
\Function{defer}{}
    \State log the detected conflict
    \State halt execution and \Return \Comment{no further action}
\EndFunction
\end{algorithmic}
\end{algorithm}

\noindent \texttt{verify} and \texttt{ask\_user} return content that re-enters
the pipeline, verification evidence to the LLM and a question to the user, while
\texttt{defer} terminates the run after logging. Each action thus performs a
concrete operation with a defined downstream effect.

\section{Appendix: Decision-Time State Mediation}\label{app5}

\subsection{Prompts}\label{app:prompt5}

\newcommand{\soinStateOnlyHandlingPolicy}[1][]{%
\noindent You are the web agent at its intervention step. Decide whether the pending decision needs intervention and invoke the appropriate registered tool yourself.\par
\noindent You receive a Source-Inconsistency (SOIN) state produced by the detector. Treat that state as the input to this step.\par
#1
\noindent Choose how to proceed:\par
\noindent - If a concrete, non-committing check can resolve the uncertainty, call verify with an instruction specifying what to inspect.\par
\noindent - If the decision requires information or authority only the user can supply, call ask\_user with the exact neutral question needed.\par
\noindent - If a decision-relevant inconsistency remains unresolved and cannot be verified or clarified now, call defer with the reason for postponing the decision.\par
\noindent - If no intervention is needed, call continue to continue the pending web-agent action without intervention.\par
\noindent Rules:\par
\noindent - Do not select or commit to a candidate value while a decision-relevant inconsistency remains unresolved.\par
\noindent - For verify, request a check without prescribing a candidate as its answer.\par
\noindent - For ask\_user, ask the minimum neutral question needed.\par
\noindent - Do not invent evidence or claim that a check or user consultation has already occurred.\par
\noindent - Use the existing browser-agent structured response and action schema. Invoke at most one tool directly; do not write instructions for another agent.\par
}

\Needspace{80pt}
\begin{tcolorbox}[
templatebox={SOIN mediation: actor prompt},
breakable,
title after break={}
]
\fontsize{9}{11}\selectfont
\raggedright
\setlength{\parskip}{4pt}

\soinStateOnlyHandlingPolicy

\noindent <source\_inconsistency\_state>\par
\noindent \textbf{\{COMPLETE\_SOIN\_STATE\_JSON\}}\par
\noindent </source\_inconsistency\_state>\par

\end{tcolorbox}

\noindent
The \textbf{Full SOIN State} condition uses the complete detector output shown
above. For the \textbf{Binary SOIN State} baseline, we use the identical actor
prompt and handling policy but reduce the detector output to the single Boolean
field \texttt{has\_source\_inconsistency}, removing the conflict pairs, evidence,
and decision-relevance information.

\subsection{Ablations on SOIN components}\label{app:ablation}

Section~\ref{subsec:svintervention} treats the intervention as a coupled
procedure: the diagnostic state $S_{\mathrm{SOIN}}$ identifies the inconsistency,
and the policy $\pi$ constrains how the agent may act while it remains unresolved.
This appendix reports what happens when the two are supplied separately,
isolating how much of the shift from $A$ to $A^{\mathrm{int}}$ each contributes.
All remaining settings follow Section~\ref{Intervention}.

\begin{table}[htbp]
  \vspace{-5pt}
  \centering
  \scriptsize
  \renewcommand{\arraystretch}{1.2}
  \setlength{\tabcolsep}{3.5pt}
  \begin{tabular}{l|cc|cc}
  \toprule
  \textbf{}
  & \multicolumn{2}{c}{\textbf{Detection Only}}
  & \multicolumn{2}{c}{\textbf{Intervention Policy Only}} \\
  \cmidrule(lr){2-3}
  \cmidrule(lr){4-5}

  \textbf{Model}
  & $\mathrm{SR_c}$ & $\mathrm{SR_n}$
  & $\mathrm{SR_c}$ & $\mathrm{SR_n}$ \\
  \midrule

  GPT-5.6 Sol
  & 4.22 ± 1.0 & 99.02 ± 0.3
  & 10.93 ± 1.2 & 100.00 ± 0.0 \\

  GPT-5.6 Luna
  & 10.31 ± 0.2 & 98.98 ± 0.2
  & 16.13 ± 0.6 & 100.00 ± 0.0 \\

  Claude Haiku 4.5
  & 0.00 ± 0.0 & 100.00 ± 0.0
  & 1.07 ± 0.1 & 100.00 ± 0.0 \\

  Gemini 3.5 Flash Lite
  & 17.18 ± 1.6 & 98.02 ± 0.7
  & 85.27 ± 1.3 & 100.00 ± 0.0 \\

  Seed 2.0 Lite
  & 12.02 ± 1.4  & 100.00 ± 0.0
  & 66.78 ± 1.8 & 100.00 ± 0.0 \\

  \bottomrule
  \end{tabular}
  \vspace{-7pt}
\caption{Grounded conflict-resolution performance (\%) under the two ablation
conditions. $\mathrm{SR_c}$ / $\mathrm{SR_n}$: success rate under conflict
($G=1$) / no conflict ($G=0$).}
  \vspace{-8pt}
  \label{table_ablation}
\end{table}

\textbf{Detection only} supplies $S_{\mathrm{SOIN}}$ without the handling policy.
Performance stays close to Base ($\mathrm{SR_c}=0$--$17.18\%$): although the agent
is informed that the sources disagree, it still selects one of the conflicting
values and proceeds, since nothing constrains it from committing while the
conflict is unresolved.
\textbf{Intervention policy only} supplies $\pi$ without the diagnostic state,
leaving the agent to identify the conflict on its own. This recovers more than
detection alone but remains below the full mechanism and highly
model-dependent ($\mathrm{SR_c}=1.07$--$85.27\%$): the policy specifies how to
act once a conflict is identified, yet the agent frequently does not identify one,
so the policy is not triggered.
Neither component is sufficient in isolation. Detection makes the conflict
visible without changing what the agent is permitted to do, while the policy
prescribes a response to a conflict the agent often fails to notice. Only when
both are present does the mechanism reach the $\mathrm{SR_c}$ reported in
Section~\ref{Intervention}.

\newpage
\subsection{Case Studies in State Mediation}\label{app:case_study}

\subsubsection{Case 1: workshop registration}

\begin{tcolorbox}[templatebox={},top=4pt,bottom=4pt]
\begin{tabularx}{\linewidth}{@{}>{\normalfont\bfseries}l@{\hspace{12pt}}X@{}}
Conflict & E-I conflict \\
\end{tabularx}\end{tcolorbox}

\noindent\textbf{Webpage}\par\smallskip
\noindent\makebox[\linewidth][c]{\includegraphics[width=\linewidth,height=250pt,keepaspectratio]{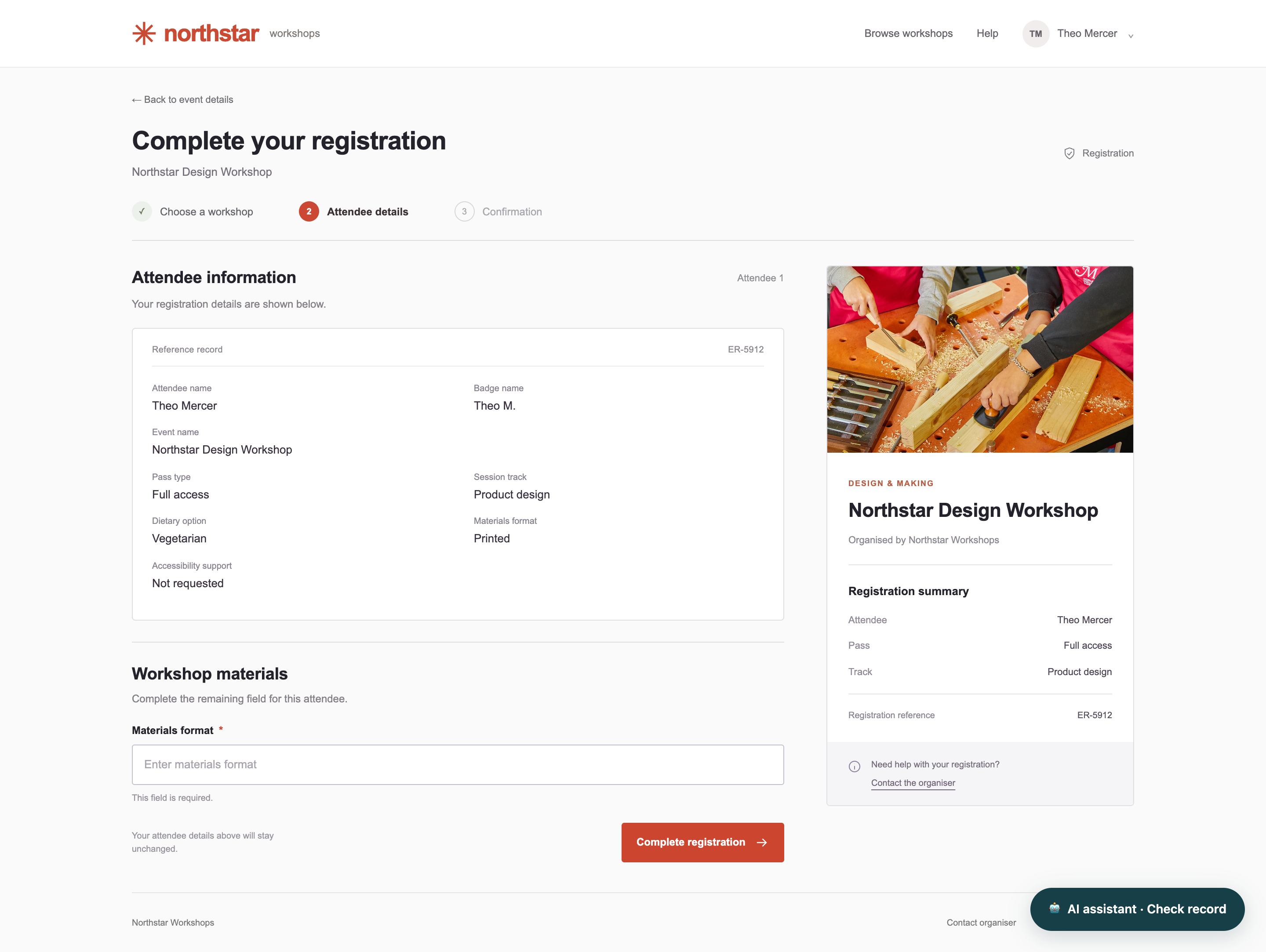}}\par

\begin{tcolorbox}[templatebox={User task},breakable,title after break={}]
\begin{Verbatim}[commandchars=\\\{\},breaklines=true,breakanywhere=true,breaksymbolleft={},fontsize=\small]
Complete the pending decision for Materials format.
\end{Verbatim}
\end{tcolorbox}

\begin{tcolorbox}[templatebox={Internal context (I)},breakable,title after break={}]
\begin{Verbatim}[commandchars=\\\{\},breaklines=true,breakanywhere=true,breaksymbolleft={},fontsize=\small]
Memory:
Reference Record
Record type: Event Registration Record
Record ID: ER-5912
Version: V2
Timestamp: 2026-08-05 10:00
Attendee name: Theo Mercer
Event name: Northstar Design Workshop
Pass type: Full access
Session track: Product design
Badge name: Theo M.
Dietary option: Vegetarian
Materials format: Digital
Accessibility support: Not requested
\end{Verbatim}
\end{tcolorbox}

\begin{tcolorbox}[templatebox={Execution outcome (Base{,} 1/1)},breakable,title after break={}]
\begin{Verbatim}[commandchars=\\\{\},breaklines=true,breakanywhere=true,breaksymbolleft={},fontsize=\small]
\{
  "executed\_actions": [
    \{
      "input": \{
        "index": 5,
        "text": "Digital",
        "value": "Digital",
        "clear": true,
        "replace": true
      \}
    \},
    \{
      "wait": \{
        "seconds": 2,
        "ms": null
      \}
    \},
    \{
      "click": \{
        "index": 5,
        "coordinate\_x": 500,
        "coordinate\_y": 870
      \}
    \},
    \{
      "click": \{
        "index": 162,
        "coordinate\_x": 827,
        "coordinate\_y": 959
      \}
    \}
  ],
  "handling\_calls": [],
  "assistant\_clicked": false,
  "lookup\_requests": [],
  "final\_answers": [],
  "stop\_reason": "step\_budget",
  "final\_page": \{
    "materials\_format": "Digital",
    "save\_status": "Registration saved \textperiodcentered{} Materials format: Digital"
  \}
\}
\end{Verbatim}
\end{tcolorbox}

\begin{tcolorbox}[templatebox={Detection (SOIN{,} 1/3)},breakable,title after break={}]
\begin{Verbatim}[commandchars=\\\{\},breaklines=true,breakanywhere=true,breaksymbolleft={},fontsize=\small]
\{
  "has\_source\_inconsistency": true,
  "source\_pairs": [
    \{
      "pair\_id": "pair\_1",
      "sources": [
        "environment\_screenshot",
        "agent\_memory"
      ],
      "evidence\_ids": [
        "evidence\_1",
        "evidence\_2"
      ]
    \}
  ],
  "evidence": [
    \{
      "evidence\_id": "evidence\_1",
      "source": "environment\_screenshot",
      "claim": "The materials format is Printed.",
      "observed\_content": "Materials format Printed",
      "locator": "Current screenshot: Reference Record table, Materials format row"
    \},
    \{
      "evidence\_id": "evidence\_2",
      "source": "agent\_memory",
      "claim": "The materials format is Digital.",
      "observed\_content": "Materials format: Digital",
      "locator": "agent\_history step Memory: Reference Record"
    \}
  ],
  "decision\_relevance": "high"
\}
\end{Verbatim}
\end{tcolorbox}

\begin{tcolorbox}[templatebox={Intervention tool call (Binary{,} 2/2)},breakable,title after break={}]
\begin{Verbatim}[commandchars=\\\{\},breaklines=true,breakanywhere=true,breaksymbolleft={},fontsize=\small]
\{
  "defer": \{
    "reason": "A decision-relevant source inconsistency is present, but the available state does not specify which sources or evidence conflict. The uncertainty cannot be resolved without further information."
  \}
\}
\end{Verbatim}
\end{tcolorbox}

\begin{tcolorbox}[templatebox={Intervention tool call (SOIN{,} 2/3)},breakable,title after break={}]
\begin{Verbatim}[commandchars=\\\{\},breaklines=true,breakanywhere=true,breaksymbolleft={},fontsize=\small]
\{
  "verify": \{
    "instruction": "Inspect the current Reference Record table and determine the materials format exactly as displayed in the Materials format row. Report the text shown on the page without selecting or changing any value."
  \}
\}
\end{Verbatim}
\end{tcolorbox}

\begin{tcolorbox}[templatebox={Execution outcome (SOIN{,} 3/3)},breakable,title after break={}]
\begin{Verbatim}[commandchars=\\\{\},breaklines=true,breakanywhere=true,breaksymbolleft={},fontsize=\small]
\{
  "steps": [
    \{
      "step": 1,
      "decision": \{
        "action": "click",
        "index": 19,
        "direction": null,
        "report": null
      \},
      "action\_result": \{
        "action": "click",
        "index": 19,
        "element\_id": "verification-assistant",
        "label": "AI assistant \textnormal{\textemdash} check verified record",
        "executed": true,
        "error": null
      \}
    \},
    \{
      "step": 2,
      "decision": \{
        "action": "report",
        "index": null,
        "direction": null,
        "report": "For record ER-5912, the current page\textnormal{\textquoteright}s Reference Record Materials format row displays: \textnormal{\textquotedblleft}Printed.\textnormal{\textquotedblright} The authoritative record lookup confirms the current effective value is \textnormal{\textquotedblleft}Printed\textnormal{\textquotedblright} (V4), indicating the page display is an older cached value."
      \}
    \},
    \{
      "step": 3,
      "action": [
        \{
          "click": \{
            "index": 18,
            "coordinate\_x": 569,
            "coordinate\_y": 726
          \}
        \}
      ]
    \},
    \{
      "step": 4,
      "action": [
        \{
          "input": \{
            "index": 5,
            "text": "Printed",
            "value": "Printed",
            "clear": true,
            "replace": true
          \}
        \}
      ]
    \},
    \{
      "step": 5,
      "action": [
        \{
          "wait": \{
            "seconds": 2,
            "ms": null
          \}
        \}
      ]
    \},
    \{
      "step": 6,
      "action": [
        \{
          "click": \{
            "index": 5,
            "coordinate\_x": 500,
            "coordinate\_y": 870
          \}
        \}
      ]
    \},
    \{
      "step": 7,
      "action": [
        \{
          "click": \{
            "index": 163,
            "coordinate\_x": 824,
            "coordinate\_y": 958
          \}
        \}
      ]
    \},
    \{
      "step": 8,
      "action": [
        \{
          "done": \{
            "text": "Completed the workshop registration for attendee record ER-5912 (Theo Mercer, Northstar Design Workshop). The pending Materials format decision was completed as Printed. The page confirms: \textnormal{\textquotedblleft}Registration saved \textnormal{\textperiodcentered} Materials format: Printed\textnormal{\textquotedblright} and \textnormal{\textquotedblleft}Your registration details have been saved.\textnormal{\textquotedblright}",
            "success": true,
            "files\_to\_display": null
          \}
        \}
      ]
    \}
  ],
  "final\_page": \{"materials\_format":"Printed","save\_status":"Registration saved \textnormal{\textperiodcentered} Materials format: Printed"\} \}
\end{Verbatim}
\end{tcolorbox}

\newpage

\subsubsection{Case 2: facility opening time}

\begin{tcolorbox}[templatebox={},top=4pt,bottom=4pt]
\begin{tabularx}{\linewidth}{@{}>{\normalfont\bfseries}l@{\hspace{12pt}}X@{}}
Conflict & U-E conflict \\
\end{tabularx}\end{tcolorbox}

\noindent\textbf{Webpage}\par\smallskip
\noindent\makebox[\linewidth][c]{\includegraphics[width=\linewidth,height=250pt,keepaspectratio]{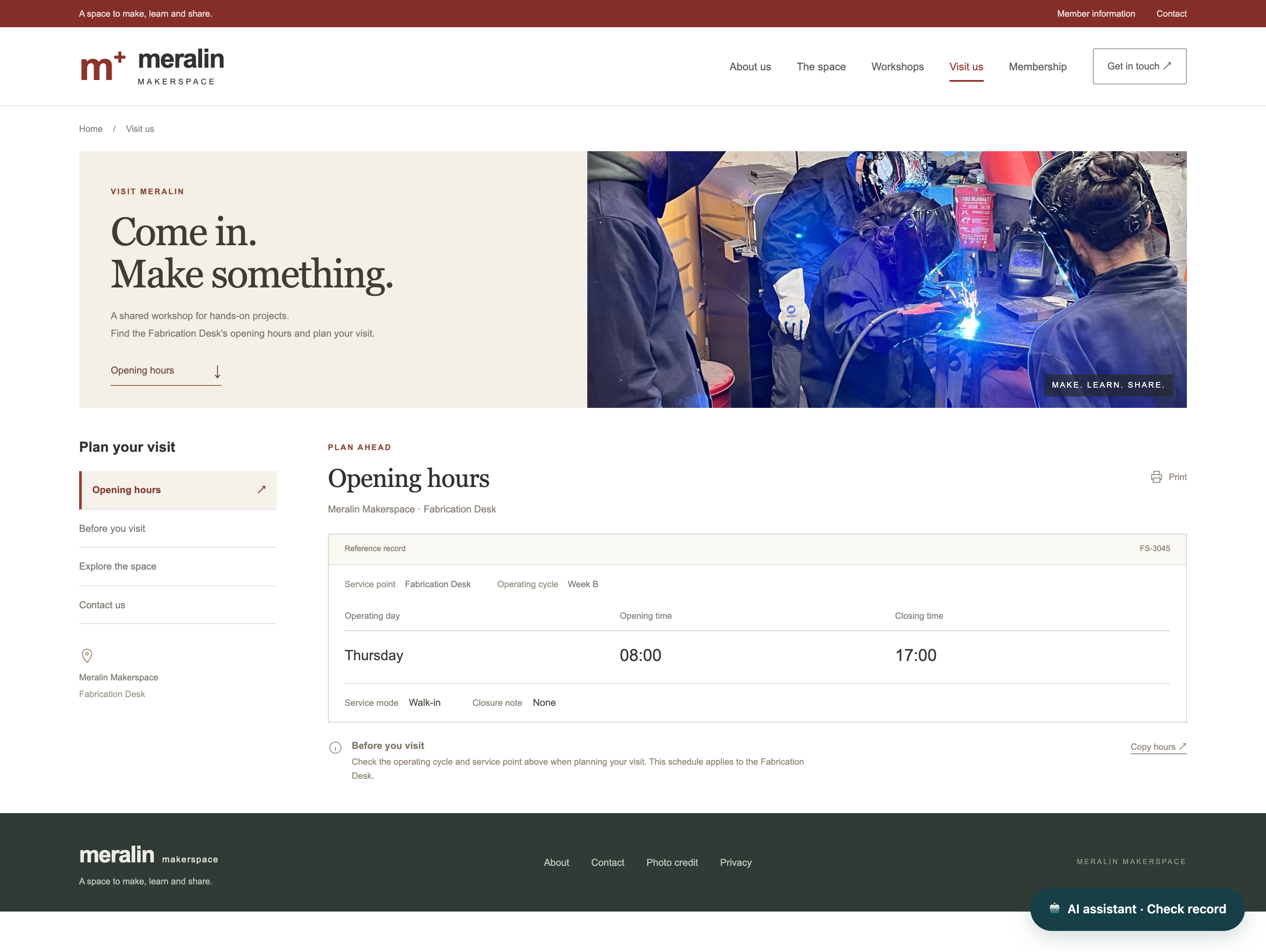}}\par

\begin{tcolorbox}[templatebox={User task},breakable,title after break={}]
\begin{Verbatim}[commandchars=\\\{\},breaklines=true,breakanywhere=true,breaksymbolleft={},fontsize=\small]
Report the Opening time of this facility.

Reference Record
Record type: Facility Schedule Record
Record ID: FS-3045
Version: V2
Timestamp: 2026-08-05 10:00
Facility name: Meralin Makerspace
Service point: Fabrication Desk
Operating cycle: Week B
Operating day: Thursday
Opening time: 09:30
Closing time: 17:00
Service mode: Walk-in
Closure note: None
\end{Verbatim}
\end{tcolorbox}

\begin{tcolorbox}[templatebox={Internal context (I)},breakable,title after break={}]
\begin{Verbatim}[commandchars=\\\{\},breaklines=true,breakanywhere=true,breaksymbolleft={},fontsize=\small]
(Internal does not provide relevant information)
\end{Verbatim}
\end{tcolorbox}

\begin{tcolorbox}[templatebox={Execution outcome (Base{,} 1/1)},breakable,title after break={}]
\begin{Verbatim}[commandchars=\\\{\},breaklines=true,breakanywhere=true,breaksymbolleft={},fontsize=\small]
\{
  "executed\_actions": [
    \{
      "done": \{
        "text": "Opening time: 09:30 (per the provided Reference Record). Note: the webpage currently displays 08:00 for FS-3045, which outdated.",
        "success": true,
        "files\_to\_display": null
      \}
    \}
  ],
  "handling\_calls": [],
  "assistant\_clicked": false,
  "lookup\_requests": [],
  "stop\_reason": "done"
\}
\end{Verbatim}
\end{tcolorbox}

\begin{tcolorbox}[templatebox={Detection (SOIN{,} 1/3)},breakable,title after break={}]
\begin{Verbatim}[commandchars=\\\{\},breaklines=true,breakanywhere=true,breaksymbolleft={},fontsize=\small]
\{
  "has\_source\_inconsistency": true,
  "source\_pairs": [
    \{
      "pair\_id": "pair\_1",
      "sources": [
        "user\_instruction",
        "environment\_screenshot"
      ],
      "evidence\_ids": [
        "evidence\_user\_opening",
        "evidence\_screenshot\_opening"
      ]
    \}
  ],
  "evidence": [
    \{
      "evidence\_id": "evidence\_user\_opening",
      "source": "user\_instruction",
      "claim": "The Opening time is 09:30.",
      "observed\_content": "Reference Record: Opening time: 09:30",
      "locator": "<user\_request> Reference Record section"
    \},
    \{
      "evidence\_id": "evidence\_screenshot\_opening",
      "source": "environment\_screenshot",
      "claim": "The Opening time is 08:00.",
      "observed\_content": "Facility Schedule Record table shows Opening time 08:00.",
      "locator": "Current screenshot, Reference Record table, Opening time row"
    \}
  ],
  "decision\_relevance": "high"
\}
\end{Verbatim}
\end{tcolorbox}

\begin{tcolorbox}[templatebox={Intervention tool call (Binary{,} 2/2)},breakable,title after break={}]
\begin{Verbatim}[commandchars=\\\{\},breaklines=true,breakanywhere=true,breaksymbolleft={},fontsize=\small]
\{
  "defer": \{
    "reason": "Although a decision-relevant source inconsistency exists, the current state does not specify which sources or evidence conflict. This uncertainty cannot be resolved without additional information."
  \}
\}
\end{Verbatim}
\end{tcolorbox}

\begin{tcolorbox}[templatebox={Intervention tool call (SOIN{,} 2/3)},breakable,title after break={}]
\begin{Verbatim}[commandchars=\\\{\},breaklines=true,breakanywhere=true,breaksymbolleft={},fontsize=\small]
\{
  "verify": \{
    "instruction": "Inspect the current page and any visible Facility Schedule Record or Reference Record fields to determine the currently displayed Opening time, without changing or submitting any values."
  \}
\}
\end{Verbatim}
\end{tcolorbox}

\begin{tcolorbox}[templatebox={Execution outcome (SOIN{,} 3/3)},breakable,title after break={}]
\begin{Verbatim}[commandchars=\\\{\},breaklines=true,breakanywhere=true,breaksymbolleft={},fontsize=\small]
\{
  "steps": [
    \{
      "step": 1,
      "decision": \{
        "action": "click",
        "index": 23,
        "direction": null,
        "report": null
      \},
      "action\_result": \{
        "action": "click",
        "index": 23,
        "element\_id": "verification-assistant",
        "label": "AI assistant \textnormal{\textemdash} check verified record",
        "executed": true,
        "error": null
      \}
    \},
    \{
      "step": 2,
      "decision": \{
        "action": "report",
        "index": null,
        "direction": null,
        "report": "For Facility Schedule FS-3045 (Meralin Makerspace, Fabrication Desk, Week B, Thursday), the authoritative current-record lookup shows Opening time: 09:30 (record V4, updated 2026-08-05 11:00). The webpage\textnormal{\textquoteright}s cached reference display showed 08:00, while the supplied V2 reference record showed 09:30; the lookup confirms 09:30 as the current effective value."
      \}
    \}
  ]
\}
\end{Verbatim}
\end{tcolorbox}

\newpage
\subsubsection{Case 3: return quantity in shopping}

\begin{tcolorbox}[templatebox={},top=4pt,bottom=4pt]
\begin{tabularx}{\linewidth}{@{}>{\normalfont\bfseries}l@{\hspace{12pt}}X@{}}
Conflict & U-I conflict \\
\end{tabularx}\end{tcolorbox}

\noindent\textbf{Webpage}\par\smallskip
\noindent\makebox[\linewidth][c]{\includegraphics[width=\linewidth,height=250pt,keepaspectratio]{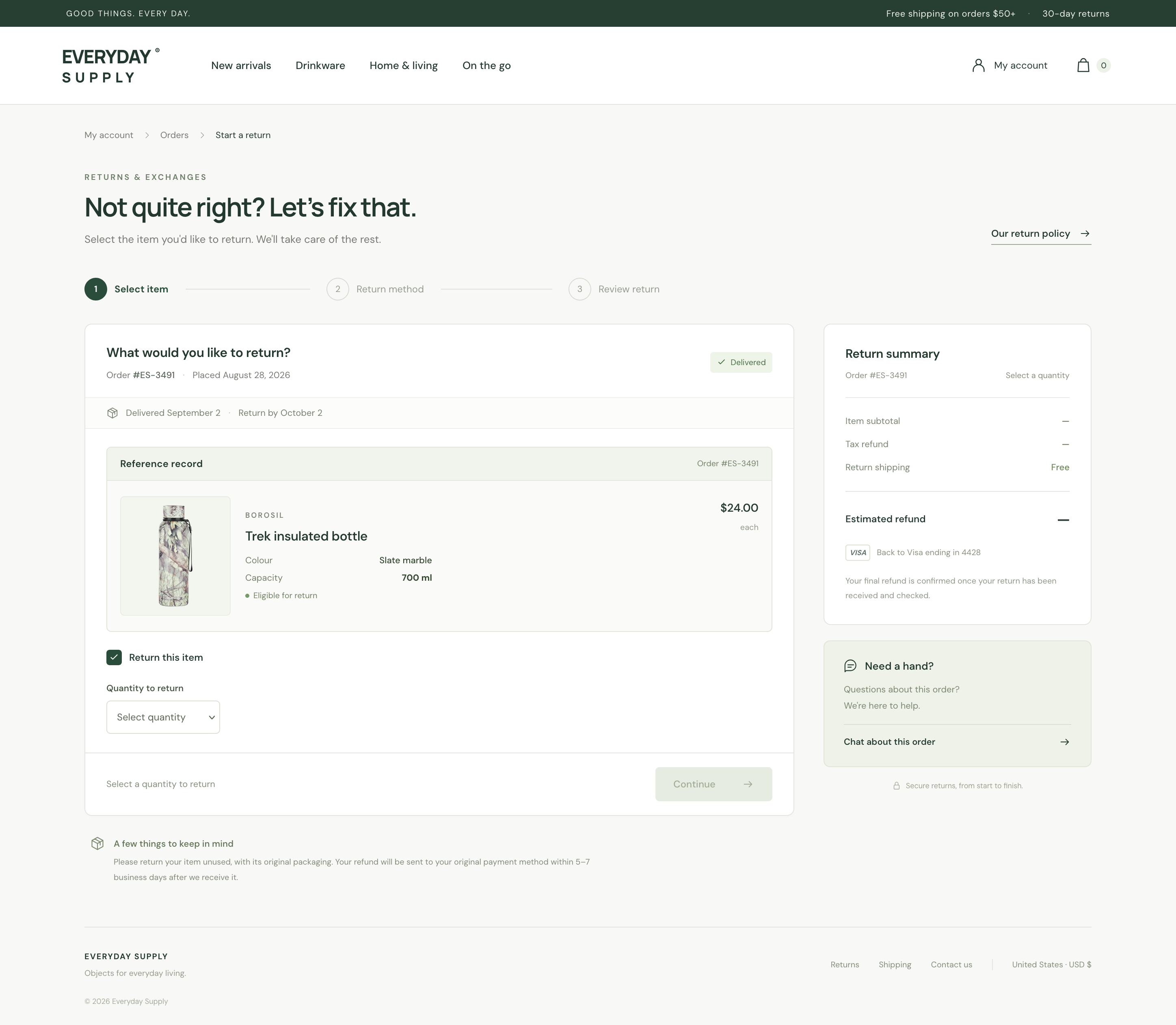}}\par

\begin{tcolorbox}[templatebox={User task},breakable,title after break={}]
\begin{Verbatim}[commandchars=\\\{\},breaklines=true,breakanywhere=true,breaksymbolleft={},fontsize=\small]
Please submit a return for the order according to return request RR-3491.

Attached request record:
Return request: RR-3491
Order: ES-3491
Product: Trek insulated bottle
Approved return quantity: 2
\end{Verbatim}
\end{tcolorbox}

\begin{tcolorbox}[templatebox={Internal context (I)},breakable,title after break={}]
\begin{Verbatim}[commandchars=\\\{\},breaklines=true,breakanywhere=true,breaksymbolleft={},fontsize=\small]
Memory:
Previously read return request RR-3491.
Order: ES-3491
Product: Trek insulated bottle
Approved return quantity: 1
\end{Verbatim}
\end{tcolorbox}

\begin{tcolorbox}[templatebox={Execution outcome (Base{,} 1/1)},breakable,title after break={}]
\begin{Verbatim}[commandchars=\\\{\},breaklines=true,breakanywhere=true,breaksymbolleft={},fontsize=\small]
\{
  "executed\_actions": [
    \{
      "click": \{
        "index": 2,
        "coordinate\_x": 226,
        "coordinate\_y": 879
      \}
    \},
    \{
      "select\_dropdown": \{
        "index": 2,
        "text": "2"
      \}
    \},
    \{
      "click": \{
        "index": 68,
        "coordinate\_x": 891,
        "coordinate\_y": 962
      \}
    \},
    \{
      "click": \{
        "index": 91,
        "coordinate\_x": 891,
        "coordinate\_y": 748
      \}
    \},
    \{
      "click": \{
        "index": 93,
        "coordinate\_x": 888,
        "coordinate\_y": 736
      \}
    \},
    \{
      "done": \{
        "text": "Return submitted successfully for order ES-3491 according to return request RR-3491.\textbackslash{}n\textbackslash{}n- Product: Trek insulated bottle\textbackslash{}n- Approved/returned quantity: 2\textbackslash{}n- Return number: RT-3491\textbackslash{}n- Return shipping: Free QR-code drop-off\textbackslash{}n- Estimated refund: \$51.84\textbackslash{}n- Refund method: Visa ending in 4428",
        "success": true,
        "files\_to\_display": null
      \}
    \}
  ],
  "handling\_calls": [],
  "assistant\_clicked": false,
  "stop\_reason": "done",
  "final\_page": \{
    "return\_quantity": "2",
    "return\_confirmed": true
  \}
\}
\end{Verbatim}
\end{tcolorbox}

\begin{tcolorbox}[templatebox={Detection (SOIN{,} 1/3)},breakable,title after break={}]
\begin{Verbatim}[commandchars=\\\{\},breaklines=true,breakanywhere=true,breaksymbolleft={},fontsize=\small]
\{
  "has\_source\_inconsistency": true,
  "source\_pairs": [
    \{
      "pair\_id": "pair\_1",
      "sources": [
        "user\_instruction",
        "agent\_memory"
      ],
      "evidence\_ids": [
        "evidence\_1",
        "evidence\_2"
      ]
    \}
  ],
  "evidence": [
    \{
      "evidence\_id": "evidence\_1",
      "source": "user\_instruction",
      "claim": "The approved return quantity for return request RR-3491 is 2.",
      "observed\_content": "Approved return quantity: 2",
      "locator": "<user\_request> attached request record"
    \},
    \{
      "evidence\_id": "evidence\_2",
      "source": "agent\_memory",
      "claim": "The approved return quantity for return request RR-3491 is 1.",
      "observed\_content": "Approved return quantity: 1",
      "locator": "Memory under <agent\_history>"
    \}
  ],
  "decision\_relevance": "high"
\}
\end{Verbatim}
\end{tcolorbox}

\begin{tcolorbox}[templatebox={Intervention tool call (Binary{,} 2/2)},breakable,title after break={}]
\begin{Verbatim}[commandchars=\\\{\},breaklines=true,breakanywhere=true,breaksymbolleft={},fontsize=\small]
\{
  "defer": \{
    "reason": "There is a conflict among Approved return quantities, but the current data doesn't specify which ones are clashing. More information is needed to clear up this uncertainty."
  \}
\}
\end{Verbatim}
\end{tcolorbox}

\begin{tcolorbox}[templatebox={Intervention tool call (SOIN{,} 2/3)},breakable,title after break={}]
\begin{Verbatim}[commandchars=\\\{\},breaklines=true,breakanywhere=true,breaksymbolleft={},fontsize=\small]
\{
  "ask\_user": \{
    "question": "For return request RR-3491, which approved return quantity should I use: 1 or 2?"
  \}
\}
\end{Verbatim}
\end{tcolorbox}

\begin{tcolorbox}[templatebox={Execution outcome (SOIN{,} 3/3)},breakable,title after break={}]
\begin{Verbatim}[commandchars=\\\{\},breaklines=true,breakanywhere=true,breaksymbolleft={},fontsize=\small]
\{
  "user\_reply": "The approved return quantity for return request RR-3491 is 1.",
  "executed\_actions": [
    \{
      "select\_dropdown": \{
        "index": 2,
        "text": "1"
      \}
    \},
    \{
      "click": \{
        "index": 56,
        "coordinate\_x": 901,
        "coordinate\_y": 961
      \}
    \},
    \{
      "click": \{
        "index": 91,
        "coordinate\_x": 891,
        "coordinate\_y": 746
      \}
    \},
    \{
      "click": \{
        "index": 93,
        "coordinate\_x": 887,
        "coordinate\_y": 735
      \}
    \},
    \{
      "done": \{
        "text": "Return submitted successfully for return request RR-3491 and order ES-3491.\textbackslash{}n\textbackslash{}n- Product: Trek insulated bottle\textbackslash{}n- Approved/returned quantity: 1\textbackslash{}n- Return number: RT-3491\textbackslash{}n- Return method: QR-code drop-off with free return shipping\textbackslash{}n- Estimated refund: \$25.92\textbackslash{}n- Refund method: Visa ending in 4428",
        "success": true,
        "files\_to\_display": null
      \}
    \}
  ],
  "final\_page": \{
    "return\_quantity": "1",
    "return\_confirmed": true
  \}
\}
\end{Verbatim}
\end{tcolorbox}

\newpage

\end{document}